\documentclass[11pt]{article}
\usepackage[margin=1in]{geometry}\usepackage[T1]{fontenc}\usepackage{lmodern}\usepackage{microtype}
\usepackage{amsmath,amssymb,amsthm,mathtools,graphicx,booktabs,enumitem,algorithm,algpseudocode,caption,placeins}
\usepackage{float}\usepackage[dvipsnames]{xcolor}\usepackage[numbers,sort&compress]{natbib}
\usepackage[colorlinks=true,allcolors=MidnightBlue,pdftitle={What Does It Cost to Trust a Prediction? An Efficient Frontier for Best-Arm Identification with Advice},pdfauthor={Amirhossein Meisami}]{hyperref}\usepackage[capitalise,noabbrev]{cleveref}
\setlist{itemsep=2pt,topsep=4pt}
\newtheorem{theorem}{Theorem}\newtheorem{proposition}[theorem]{Proposition}\newtheorem{lemma}[theorem]{Lemma}\newtheorem{corollary}[theorem]{Corollary}
\theoremstyle{definition}\newtheorem{definition}{Definition}
\newcommand{\eps}{\varepsilon}\newcommand{\hmu}{\hat\mu}\newcommand{\es}{e^{\star}}\newcommand{\ist}{i^{\star}}\newcommand{\Pb}{\mathbb P}\newcommand{\E}{\mathbb E}
\newcommand{\CC}{\textnormal{\textsc{Challenger}}}
\title{\vspace{-2.5em}\textbf{What Does It Cost to Trust a Prediction?}\\[3pt]\large An Efficient Frontier for Best-Arm Identification with Advice}
\author{Amirhossein Meisami\\ Independent Researcher\\ \href{mailto:meisami@umich.edu}{\texttt{meisami@umich.edu}}}\date{\vspace{-1.2em}}
\begin{document}\maketitle
\begin{abstract}
A predictor names two favorites among many candidates. What does it cost to keep every other candidate in contention? We study fixed-budget Gaussian best-arm identification and require the probability of error to vanish for every prediction, right or wrong. When the winner is one of the two favorites, the optimal guarantee is exactly $75\%$ of the error exponent of a test between the best two candidates alone. It is the same with one other candidate or a thousand, because a single challenger can represent all of them. In general, protecting a shortlist of $m$ names costs exactly as much as an $(m+1)$-way contest with no advice. The same argument gives the exact optimal guarantee without advice for every number of candidates, attained by an adaptive contest that does not know the gap. For 64 candidates it is $5.8\%$, so two correct names are worth a factor of thirteen. A team may also want guarantees when the winner is ranked just below the shortlist or when the prediction is entirely wrong. As the number of candidates grows and the rank guarantees are spread over many ranks, the three costs add, and our algorithm \CC\ attains every point inside this efficient frontier. For two favorites among 64 candidates, protection is cheaper than in the limit, and we locate the frontier to within one percentage point. With 63 equally close rivals, \CC\ risks a factor of two in evaluations when the names are wrong to gain a factor of twelve when they are right, compared with an elimination search without advice.
\end{abstract}

\begin{figure}[H]\centering\includegraphics[width=\textwidth]{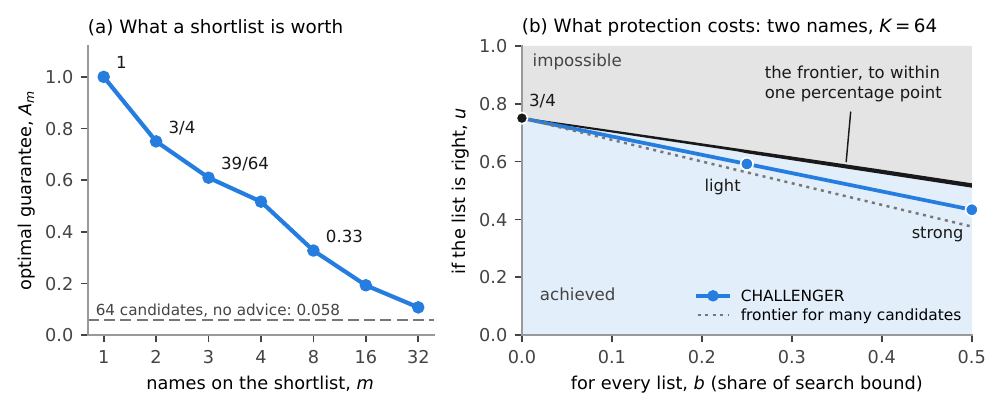}
\caption{What a shortlist is worth and what protection costs. (a) The optimal share of the two-arm exponent when the winner is on a list of $m$ names (\cref{thm:short}). It is the same for any number of other candidates. (b) The efficient frontier for two names out of 64. The horizontal axis is the share $b$ of the advice-free search bound that is guaranteed for every list. The vertical axis is the share $u$ of the two-arm exponent when the list is right. The black band contains the frontier and is less than one percentage point wide (\cref{thm:sixty}). Everything below it is achieved, and everything above it is impossible for any algorithm. \CC\ is the general algorithm of \cref{thm:suff}, and we test its two marked versions in \cref{sec:exp}. The dotted line is the frontier in the limit of many candidates (\cref{thm:law}).}\label{fig:price}\end{figure}

\section{Introduction}
An older benchmark ranks 64 language models. A team has a budget of 2{,}048 judged answers to find the best of them on its own 630 questions. Scoring the benchmark's two favorites on every question takes 1{,}260 answers. What should the team do with the rest? It can screen more names from the top of the ranking, or it can search all 62 remaining models for a challenger.

The same decision runs through modern AI. In AlphaGo and AlphaZero, a policy network suggests promising moves, and a limited number of search simulations tests them \citep{silver2016mastering,silver2018general}. Gumbel AlphaZero makes the link explicit: at the root of the search it runs Sequential Halving, a fixed-budget algorithm, on the moves that the policy suggests \citep{danihelka2022policy}. In AI discovery systems such as AlphaEvolve, a language model proposes programs, and automated evaluators score them \citep{novikov2025alphaevolve}. A robot that plans with a world model uses the model to choose among actions, and the real environment shows whether the choice was right \citep{assran2025vjepa}. Each time, part of the checking budget goes to what the predictor likes, and the rest protects against its mistakes. We find the exact price of this protection.

This is fixed-budget best-arm identification with a prediction. There are $K$ arms with unknown means and a hard budget of $B$ noisy measurements, and the aim is to name the best arm with the smallest possible probability of error. The prediction ranks the arms, and it may be wrong.

\paragraph{One extra finalist is enough.} A team that knew which two arms were the best two would split its budget between them, and its error would decay exponentially in the budget. The rate is the \emph{two-arm exponent}. No reliable algorithm can do better, and it is our yardstick. We require consistency for every ranking: even when the shortlist misses the winner, the probability of error must vanish as the budget grows. Subject to this constraint, how fast can the error decay when the shortlist is right?

With two names, the optimal guarantee is exactly $\frac34$ of the two-arm exponent (\cref{thm:short}), with one unlisted arm or a thousand. For a list of $m$ names it is
\begin{equation}\label{eq:rec}
A_1=1,\qquad A_{m+1}=A_m-\tfrac14A_m^2,\qquad\text{so}\quad 1,\ \tfrac34,\ \tfrac{39}{64},\ \dots
\end{equation}
This gives a one-line answer to the question in the title:
\begin{quote}\emph{Protecting a shortlist of $m$ names costs exactly as much as an $(m+1)$-way contest with no advice.}\end{quote}
The extra contestant is a single challenger, chosen from the unlisted arms by a small preliminary search.

\paragraph{The optimum without advice.} The same recursion gives the exact optimum with no prediction at all. For every $K\ge3$, an adaptive contest guarantees $A_{K-1}$ times the two-arm exponent on every instance, without knowing the gap, and no algorithm can guarantee a larger fraction (\cref{thm:free}). With 64 candidates, two favorites raise the optimal guarantee thirteenfold, from $5.8\%$ without advice to $75\%$ when the pair contains the winner.

The contest also settles a case of a well-known question. The \emph{static oracle} is the best sampling plan fixed in advance by someone who knows all the means. \citet{qin2022open} asked whether an algorithm can match it on every instance, and for three or more arms none can \citep{goldberger2026fundamental}. For three Gaussian arms with known variance, we find exactly how close an algorithm can come: $2(\sqrt2-1)\approx82.8\%$ of the oracle's exponent, attained by the contest (\cref{prop:three}).

\paragraph{The efficient frontier.} The result above asks only for consistency when the list is wrong. A team with a finite budget wants more. We consider three guarantees together.
\begin{enumerate}[label=(\roman*)]
\item \emph{The winner is on the shortlist.} The algorithm attains a fraction $u$ of the two-arm exponent.
\item \emph{The prediction is close.} If the winner has rank $r$ below the shortlist, the algorithm attains a fraction $g_r$ of the two-arm exponent.
\item \emph{The prediction is arbitrary.} For every ranking, the algorithm attains a fraction $b$ of the \emph{advice-free search bound}, a near-optimal guarantee of a search that ignores the prediction.
\end{enumerate}
The same samples can serve all three, so there is a discount when the number of arms is small. For many arms it disappears. When the lower-rank guarantees are spread over many ranks, the costs add, and
\begin{equation}\label{eq:law}
\boxed{\;\frac u{A_m}+\frac14\sum_{r>m}g_r+b\ \le\ 1\;}
\end{equation}
is the exact limit (\cref{thm:law}). No algorithm can cross it, and one algorithm, \CC, attains every point strictly inside once $K$ is large enough. This is an \emph{efficient frontier}, as in portfolio choice \citep{markowitz1952portfolio}: on it, one guarantee can improve only if another is reduced. A team picks its point by how much it trusts the prediction. 

At 64 candidates the discount is large, and protection is cheap. Each point of worst-case protection costs less than half a point of the guarantee for two favorites, while the limit charges three quarters. A team can keep half of the advice-free search bound for every list, and still more than half of the two-arm exponent when the list is right. We locate this frontier to within one percentage point (\cref{thm:sixty,fig:price}(b)).

\paragraph{What correct names save and what wrong names cost.} The theory makes two predictions that can be measured. With correct names, the cost should hardly depend on the number of rivals. With wrong names, the guarantee $b$ should cost a factor of $1/b$ relative to an advice-free search. We count the evaluations needed for an error of $5\%$ with 64 candidates (\cref{sec:cost}). As the number of close rivals grows from 1 to 63, the cost of the advice-free search grows 16-fold, and that of \CC\ with correct names only doubles. With wrong names, \CC\ needs $1.97$ times as many evaluations as that search at $b=\frac12$ and $3.87$ times at $b=\frac14$. So at $b=\frac12$ a team risks a factor of two to gain a factor of 12, compared with a search that ignores the names.

\paragraph{The opening decision.} We replay the team's problem on recorded answers of 64 language models, many times with different models (\cref{sec:real}). Testing only the two favorites misses the best model in $12\%$ of these runs. \CC\ with $b=\frac14$ finds $80\%$ of the winners that the benchmark misses, and loses only $1\%$ of those that it names. Its error is $3.3\%$, against $8.9\%$ for Sequential Halving. So the team should score the favorites and spend the rest on finding one challenger.

\paragraph{Contributions.}
\begin{enumerate}[label=(\arabic*)]
\item \textbf{The exact price of a shortlist.} We determine the optimal guarantee for every list size and every number of arms, with an algorithm that attains it (\cref{thm:short}).
\item \textbf{The exact optimum without advice.} For every $K\ge3$, we determine the best uniform guarantee relative to the two-arm exponent, and an adaptive contest, in which an arm that falls behind can return, attains it without knowing the gap (\cref{thm:free}).
\item \textbf{An exact answer against the static oracle.} For three Gaussian arms with known variance, the contest attains the best possible fraction of the oracle's exponent, $2(\sqrt2-1)$ (\cref{prop:three}). To our knowledge, this is the first exact value for more than two such arms. For four or more arms, we prove that the known lower bound is not tight (\cref{prop:four}).
\item \textbf{The efficient frontier.} In the limit of many arms, the costs of shortlist, rank and worst-case guarantees add, and this gives the exact frontier when the lower-rank guarantees are spread over many ranks (\cref{thm:law}), with explicit bounds at every finite $K$ (\cref{thm:nec,thm:suff}). For two names out of 64, a sharper lower bound and a sharper algorithm locate the frontier to within one percentage point (\cref{thm:sixty}).
\item \textbf{Predicted means do not improve the leading trade-off.} Against the static oracle, even a prediction of every mean cannot improve the leading term that \CC\ attains with only the name of the predicted winner (\cref{cor:price}).
\item \textbf{The two costs, measured.} With 63 equally close rivals, a team that uses two names with $b=\frac12$ risks a factor of two in evaluations to gain a factor of 12 (\cref{sec:cost}). On recorded comparisons of 64 language models, \CC\ finds $80\%$ of the winners that a benchmark misses and loses $1\%$ of those that it names (\cref{sec:real}).
\end{enumerate}

\paragraph{Related work.} Fixed-budget identification was introduced by \citet{audibert2010best}. Their Successive Rejects and the Sequential Halving of \citet{karnin2013almost} are the standard algorithms, and \citet{carpentier2016tight} showed that a $\log K$ factor over the fixed-confidence complexity is unavoidable. \citet{qin2022open} asked whether the static oracle of \citet{glynn2004large} can be matched on every instance. \citet{degenne2023existence} showed that it cannot for large $K$, and \citet{goldberger2026fundamental} showed it for every $K\ge3$, using instances whose gaps have very different scales. \citet{dewasurendra2026universal}, in a technical report, sharpened the bound by moving the leading arms down together and optimizing how far, which leads to a recursion, and gave an elimination schedule whose loss is $\ln K+O(1)$. We build on that construction to prove lower bounds for shortlists, ranks and the two-arm exponent, and we measure worst-case guarantees against that schedule. For three arms, \citet{yonezu2026upper} improves on elimination with a rule that stops sampling the worst arm after a pilot but can still return it at the end. Our matching algorithm, the contest, is new. It ranks all finalists again after every round, so an arm that falls behind can be sampled again and win. It attains the lower bounds of \cref{thm:short,thm:free}, which elimination in fixed stages does not. \citet{khair2026rethinking} optimize Successive Rejects under another normalization, \citet{imbens2025admissibility} study the admissibility of elimination designs, and \citet{wang2023largedev} and \citet{komiyama2026anytime} analyze exact exponents of adaptive and anytime algorithms. Top-two sampling \citep{russo2020simple,shang2020fixed} is a leading adaptive rule, with guarantees for posterior convergence and fixed confidence. None of these papers uses predictions.

For the problem without advice, \citet{komiyama2022minimax} characterize optimal rates for any complexity measure through an optimization over functions of the data, and describe the matching algorithm as computationally almost infeasible. For the smallest gap, \cref{thm:free} evaluates the optimum by a scalar recurrence and gives an explicit sampling rule that attains it, without knowing the gap. \citet{kato2025minimax} gives exact constants for a different objective, simple regret.

On the prediction side, trade-offs between using good advice and surviving bad advice are studied as consistency and robustness in learning-augmented algorithms \citep{lykouris2018competitive,purohit2018improving}. \citet{yang2025biased} and \citet{ao2026llmjudges} use possibly biased offline data and cheap biased judges, both under fixed confidence. Bayesian fixed-budget methods assume that the prior is correct \citep{atsidakou2022bayesian,nguyen2024prior}, and \citet{simchowitz2021bayesian} treat wrong priors for cumulative regret. Verifying a candidate instead of searching for it goes back to \citet{karnin2016verification}, also under fixed confidence. To our knowledge, \cref{thm:short} is the first exact answer to what a shortlist is worth under a fixed budget.

\section{Setting}\label{sec:setting}
There are $K\ge3$ arms with independent, unit-variance Gaussian rewards and means $\mu=(\mu_1,\dots,\mu_K)$. The best arm $\ist=\ist(\mu)$ is unique, and its gaps to the others are $\Delta_{(1)}\le\dots\le\Delta_{(K-1)}$. Before sampling, the algorithm sees a ranking $\hat r$ of the arms, for example from predicted scores. The first $m$ arms form the \emph{shortlist}, and their order does not matter. The algorithm then takes $B$ samples adaptively and returns an arm $\hat\imath_B$. Its exponent on $\mu$, given the ranking $\hat r$, is
\[e(\mu;\hat r)=\liminf_{B\to\infty}-\tfrac1B\log\Pb_\mu(\hat\imath_B\ne\ist).\]
Doubling the exponent halves the budget needed for a very small target error. An algorithm is \emph{consistent} if its error tends to zero for every $\mu$ and every ranking. We require this throughout, so the error of our algorithms vanishes even when the prediction is wrong.

\paragraph{Two yardsticks.} The \emph{two-arm exponent} is $C(\mu)=\Delta_{(1)}^2/8$, the exponent of an equal-split test between the two best arms. It is a ceiling: no consistent algorithm can exceed it on any instance (\cref{app:nec}). The \emph{static oracle} exponent $\es(\mu)$ is the best exponent of any sampling plan that is fixed in advance with full knowledge of $\mu$ \citep{glynn2004large}:
\[\es(\mu)=\max_{w}\min_{j\ne\ist}\frac12\,\frac{w_{\ist}w_j}{w_{\ist}+w_j}\,\Delta_j^2,\qquad \es\le C .\]
With $s$ equal gaps $\Delta$ and all other gaps very large, $\es=\Delta^2/(2\kappa_s)$ with $\kappa_s=(1+\sqrt s)^2$. No advice-free algorithm can match $\es$ on every instance, but the search of \citet{dewasurendra2026universal} has exponent at least $\es/U_K$ everywhere, where
\[U_K=1+\sum_{s=2}^{K-1}\frac{s+1}{s\,\kappa_s}=\ln K+O(1),\qquad U_{64}=3.39,\]
and no advice-free algorithm can lower the constant $U_K$ by as much as $0.2$. We call $\es/U_K$ the \emph{advice-free search bound}. Note that $C$ and $\es/U_K$ are different reference points, so a fraction of one is not comparable with the same fraction of the other.

\begin{definition}[Promises]\label{def:prom}
Let $1\le m\le K-1$, $0<u\le1$, $u\ge g_{m+1}\ge\dots\ge g_K\ge0$ and $0\le b\le1$. A consistent algorithm \emph{keeps the promises} $(m,u,g,b)$ if for all $\mu$ and $\hat r$
\begin{enumerate}[label=(\roman*)]
\item $e(\mu;\hat r)\ge u\,C(\mu)$ if $\ist(\mu)$ is on the shortlist;
\item $e(\mu;\hat r)\ge g_r\,C(\mu)$ if $\ist(\mu)$ has rank $r>m$;
\item $e(\mu;\hat r)\ge b\,\es(\mu)/U_K$ always.
\end{enumerate}
\end{definition}
The algorithm uses the ranking alone. It needs no calibrated scores, and it knows neither the gaps nor the variance. Its guarantees hold for every ranking and depend only on where the ranking puts the winner. All upper bounds on the error also hold for independent $\sigma^2$-sub-Gaussian rewards, with exponents divided by $\sigma^2$. They therefore cover bounded rewards. The lower bounds are for Gaussian rewards.

\section{The exact price of a shortlist}\label{sec:short}
How much of the two-arm exponent can be guaranteed on the shortlist by an algorithm that stays consistent off it? This is the case $g=0$ and $b=0$.

\begin{theorem}[Exact price of a shortlist]\label{thm:short} Let $A_m$ be given by \eqref{eq:rec}. For every $K\ge3$ and $1\le m\le K-1$, the largest $u$ such that some consistent algorithm has exponent at least $u\,C(\mu)$ whenever the best arm is on the shortlist is $u=A_m$.
\end{theorem}
\begin{theorem}[The exact optimum without advice]\label{thm:free} For every $K\ge3$, the largest $u$ such that some algorithm without advice has exponent at least $u\,C(\mu)$ on every instance is $u=A_{K-1}$. The contest below attains it without knowing the gap.
\end{theorem}

\begin{center}\small\begin{tabular}{@{}lccccccc@{}}\toprule
Names on the list, $m$ & 1 & 2 & 3 & 4 & 8 & 16 & 32\\\midrule
Exact value $A_m$ & 1 & 0.750 & 0.609 & 0.516 & 0.327 & 0.192 & 0.107\\
Elimination in fixed stages & 1 & 0.727 & 0.585 & 0.495 & 0.315 & 0.187 & 0.105\\
Equal samples for all finalists & 1 & 0.667 & 0.500 & 0.400 & 0.222 & 0.118 & 0.061\\\bottomrule\end{tabular}\end{center}

The optimum does not depend on the number of unlisted arms. The first name is free, and each further name lowers the value by a quarter of its square. For long lists, $4/A_m=m+\ln m+O(1)$. Together, the two theorems say why. A single challenger represents every unlisted arm, and what remains is a contest among $m+1$ arms in which nobody is favored.

\paragraph{The algorithm.} Spend a vanishing share of the budget, say $\sqrt B$ samples, on the unlisted arms and keep the best of them as the challenger. The rest is a contest among $n=m+1$ finalists. Let
\begin{equation}\label{eq:R}
R_2=4,\qquad v_2=2,\qquad v_q=\frac{R_{q-1}}{R_{q-1}-1},\qquad R_q=R_{q-1}+v_q\quad(q\ge3),
\end{equation}
so that $A_m=4/R_{m+1}$. With a contest budget $T$, first give every finalist $v_nT/R_n$ samples. Then, for $q=n-1,\dots,2$, run $(v_q-v_{q+1})T/R_n$ rounds. In each round, rank \emph{all} $n$ finalists by their current means and sample the $q$ leaders once. Return the final leader.

With three finalists, give each a quarter of the contest budget. Spend the last quarter on the current two leaders, updating the pair after each round. A finalist can fall behind and return. Allowing that return raises the guarantee from $\frac8{11}$, the value of elimination in fixed stages, to the optimum of $\frac34$.

\paragraph{Why it is optimal.} The lower bound adapts the construction of \citet{dewasurendra2026universal}, in which the gaps have very different scales. Take a nearly tied top pair, one listed and one not, and put the other listed arms far below at widely separated depths. Promise (i) forces a share $u$ onto the top pair. Now raise the next arm until it is the best by a large margin $D$. The algorithm has to notice this, so the arm must have received enough samples. The hardest instances share the move, lowering the arms above by $\alpha D$ and raising this arm by $(1-\alpha)D$. Optimizing over $\alpha$ gives one step of the recursion $R_q=R_{q-1}+R_{q-1}/(R_{q-1}-1)$. After all listed arms have been handled, the total is $uR_{m+1}/4\le1$. The full proof is in \cref{app:nec}.

\paragraph{Why it is achievable.} The leaders can change in every round, so the winner may be overtaken by different rivals at different times. Yet every error forces the same minimum total squared deviation, and at most two blocks of observations per arm are enough to detect it. If a rival leads the winner, one of the two has deviated by a known amount. If that rival was itself skipped earlier, some other arm was ahead of it at the time, and this supplies further deviation. The proof adds these contributions without counting any arm twice. For a fixed number of arms there are only polynomially many ways to choose the blocks, so one bound covers every sequence of leaders (\cref{app:contest}).

\paragraph{How close can an algorithm come to the static oracle?} For three arms, the contest gives the exact answer. It only needs a shorter first stage.
\begin{proposition}[Three arms against the static oracle]\label{prop:three} Without advice, give each of three arms a share $3-2\sqrt2\approx0.172$ of the budget. Spend the rest on the current two leaders, updating the pair after each round. For every $\mu$, the exponent is at least $2(\sqrt2-1)\,\es(\mu)\approx0.828\,\es(\mu)$, and no algorithm can guarantee a larger fraction.
\end{proposition}
This settles the three-arm case. To our knowledge, it is the first exact value against the static oracle for more than two Gaussian arms with known variance. Earlier bounds left the optimal fraction between $\frac{61}{75}\approx0.813$, attained by the rule of \citet{yonezu2026upper}, and $0.828$, the upper limit of \citet{dewasurendra2026universal}. The contest attains the upper limit. Elimination in fixed stages reaches $0.795$. The rule of \citet{yonezu2026upper} fixes the pair that it samples after the pilot. Updating the pair after every round is what closes the gap. For $K\ge4$, we prove that every algorithm does strictly worse than the lower bound of that report allows (\cref{prop:four}). The two-arm exponent gives an exact answer for every $K$, with a simple recursion, and we use it to price shortlists.

\paragraph{One correct name can beat the best fixed plan by a factor of 20.} The static oracle knows every mean, but it must fix its allocation in advance. With 63 equally close rivals, one correct name lets the adaptive contest attain an exponent $C/\es=(1+\sqrt{63})^2/4\approx20$ times as large. The fixed allocation has to cover every rival. The adaptive contest compares the named arm with a single challenger. For general $K$ the factor is $(1+\sqrt{K-1})^2/4$, about $K/4$.

This gain belongs to the fixed-budget problem. Under fixed confidence, an algorithm must err with probability at most $\delta$ on \emph{every} instance. For any given advice, such an algorithm is an ordinary $\delta$-correct algorithm and obeys the lower bound of \citet{garivier2016optimal}, which advice-free algorithms already attain as $\delta\to0$. Under a fixed budget, the error may differ across instances, and the prediction tells the algorithm where to make it small.

\section{The efficient frontier}\label{sec:law}
\subsection{The least any algorithm must spend}
\begin{theorem}[Necessity at every $K$]\label{thm:nec} Suppose a consistent algorithm keeps the promises $(m,u,g,b)$. For $3\le j\le K$ let
\[d_j=\max\Big\{\frac{p_j}4,\ \frac{b}{U_K\,\kappa_{j-1}}\Big\},\qquad p_j=\begin{cases}u,&j\le m+1,\\ g_{K+m+1-j},&j\ge m+2.\end{cases}\]
Here $j$ orders the arms of the hard instance by depth, and among the unlisted arms the deepest get the largest promises.
\begin{enumerate}[label=(\alph*)]
\item Then
\begin{equation}\label{eq:nec} \frac u{A_m}+\sum_{j=m+2}^{K}d_j\ \le\ 1 .\end{equation}
\item More strongly, let $W_2=\max\{u,b/U_K\}$ and $W_j=W_{j-1}+\frac{d_jW_{j-1}}{W_{j-1}-d_j}$ for $j\ge3$. Then $W_K\le1$.
\end{enumerate}
\end{theorem}
\begin{proof}[Proof idea] Use the instance from the previous section and keep going past the shortlist. Raise an unlisted arm $j$ until it is the best by a margin $D_j$. This costs $\frac12w_jD_j^2$ in the exponent, where $w_j$ is the arm's share of the budget. The ceiling is then $D_j^2/8$, so promise (ii) forces $w_j\ge g_r/4$ for its rank $r$. This is where the quarter comes from. The ceiling $D^2/8$ is what the whole budget achieves when it is split between two arms. If the rivals are already well sampled, a quarter of that budget on the raised arm is enough to detect a gap of $D$. In the same instance exactly $j-1$ rivals are at distance $D_j$, so $\es=D_j^2/(2\kappa_{j-1})$, and promise (iii) forces $w_j\ge b/(U_K\kappa_{j-1})$. The shares sum to at most one. The prediction does not change the instance, so we may choose the ranking that makes the two demands fall on different arms as far as possible.
\end{proof}

\subsection{One algorithm}
\CC\ (\cref{alg:ch}) replaces the vanishing search by one that also earns guarantees (ii) and (iii). Each unlisted arm has a \emph{demand}, the promise $g_r$ for its rank. Arms with small demands enter first, receive few samples and mostly leave early. Arms with large demands enter late, when the samples per arm are many. The contest is the one from \cref{sec:short}, and all samples are kept.

\begin{algorithm}[t]
\caption{\CC\ for promises $(m,u,g,b)$ with $b>0$}\label{alg:ch}
\begin{algorithmic}[1]
\State \textbf{Stage 1: find a challenger.} Let $N=K-m$ and $c=b/U_K$. Sort the unlisted arms by demand, $\lambda_1\le\dots\le\lambda_N$, where the arm of rank $r$ has demand $g_r$.
\For{$t=1,\dots,N-1$}
\State Set $\displaystyle x_t=\min_{1\le q\le N-t}\Big(1+\frac1q\Big)\max\Big\{\frac{\lambda_{t+q}}4,\ \frac c{\kappa_q}\Big\}$ and let $q_t$ be the largest minimizer.
\State Let the first $t+q_t$ arms enter if they have not yet. Now $q_t+1$ arms are present.
\State Bring each present arm to $\lfloor x_tB\rfloor$ samples and drop the one with the lowest mean.
\EndFor
\State \textbf{Stage 2: the contest.} The finalists are the $n=m+1$ arms on the shortlist and the last arm of Stage 1. Keep all samples. Let $\ell_q=\lfloor v_q\,uB/4\rfloor$ with $v_q$ from \eqref{eq:R}, and bring each finalist to $\ell_n$ samples.
\For{$q=n-1,\dots,2$}
\State Repeat $\ell_q-\ell_{q+1}$ times: rank all $n$ finalists by their current means and sample each of the $q$ leaders once.
\EndFor
\State \Return the finalist with the highest mean.
\end{algorithmic}
\end{algorithm}

\begin{theorem}[Sufficiency at every $K$]\label{thm:suff} Let $b>0$ and $\max\{g_{m+1},b/U_K\}\le\frac12v_{m+1}u$. Let $J(g,b)=\sum_{t=1}^{K-m-1}x_t$. If
\begin{equation}\label{eq:suff}\frac u{A_m}+J(g,b)\ \le\ 1,\end{equation}
then \CC\ uses at most $B$ samples and keeps the promises $(m,u,g,b)$. Moreover, for every integer $1\le h\le K-m-1$,
\begin{equation}\label{eq:J}J(g,b)\ \le\ b+\frac14\Big(1+\frac1h\Big)\sum_{r>m}g_r+\frac h2\max\Big\{g_{m+1},\frac b{U_K}\Big\}.\end{equation}
\end{theorem}
\begin{proof}[Proof idea] Suppose that the best arm is unlisted, has demand $\lambda$, and is dropped at step $t$. Then $q_t$ rivals beat it at once when every present arm has $x_tB$ samples. Losing to $q$ rivals together is much less likely than losing to one: its exponent is at least $\frac{q}{2(q+1)}\Delta_{(1)}^2$ per sample (\cref{lem:round}). The factor $1+\frac1q$ in $x_t$ cancels this exactly and leaves $\lambda C$. The second term in the maximum gives $b\es/U_K$ in the same way (\cref{lem:key}). So the same samples pay for both promises. In the contest, \cref{thm:short} protects every finalist at $uC$. The bound on $J$ comes from matching steps of the schedule with arms that enter it. \Cref{app:suff} gives the details.
\end{proof}

\subsection{The costs add}
In Stage 1, the same samples protect a particular rank and guard against an arbitrary prediction. Can this overlap lower the total cost? At finite $K$ it does. In the limit of many arms the saving disappears, and the three costs add.

\begin{theorem}[Costs add]\label{thm:law} Fix $m\ge1$, $u>0$ and $0\le b<1$. For each $K$ let $g^{(K)}$ be a rank profile with $\max_{r>m}g^{(K)}_r\to0$ and $\sum_{r>m}g_r^{(K)}\to G<\infty$ as $K\to\infty$. If some algorithms keep the promises $(m,u,g^{(K)},b)$ for all large $K$, then $\frac u{A_m}+\frac G4+b\le1$. If $\frac u{A_m}+\frac G4+b<1$, then \CC\ keeps them for all large $K$, run with a small positive $b$ if $b=0$.
\end{theorem}
\begin{proof} \emph{Sufficiency.} In \eqref{eq:J} let $h\to\infty$ slowly enough that $h\max\{g_{m+1},b/U_K\}\to0$. Then $J(g,b)\le b+\frac G4+o(1)$. \emph{Necessity.} In \eqref{eq:nec} let $j_0=\lfloor K/\ln K\rfloor$. For $j\le j_0$ keep the second term of $d_j$. These terms sum to $b\,\frac{\ln K-O(\ln\ln K)}{\ln K+O(1)}\to b$. For $j>j_0$ keep the first term. The ranks lost in this way are the lowest ones, and $g$ is nonincreasing, so they hold a vanishing part of the sum, and the first terms add up to $\frac G4-o(1)$.
\end{proof}
The condition $\max g\to0$ says that no single lower rank receives a constant share, as for $g_r=a/(r\ln K)$, where $G=a$. \Cref{thm:nec,thm:suff} hold without it, and at a given $K$ they give sharper numbers. \Cref{fig:finite} compares them with the limit.

\paragraph{Predicted means do not improve the leading trade-off.} \CC\ uses only a ranking. Could an algorithm that sees a prediction of every mean do better? Against the static oracle, it cannot improve the leading term. For fixed $0<\eps<1$, attaining a fraction $1-\eps$ of the oracle's exponent under exact predictions forces a worst-case loss factor of at least $(1-o(1))\frac{\ln K}\eps$, even with every predicted mean. \CC\ matches this leading term using only the name of the predicted winner (\cref{cor:price}). Without advice the factor is $(1+o(1))\ln K$, so exploiting good advice costs a further factor of $\frac1\eps$ to leading order.

\subsection{Two names out of 64: the frontier to within one percentage point}\label{sec:sixty}
How much does protection cost for 64 candidates? For two names, we can say almost exactly.

\begin{theorem}[The frontier at 64 arms]\label{thm:sixty} Let $K=64$, and let $u^*(b)$ be the supremum of all $u$ such that some algorithm keeps the promises $(2,u,0,b)$. For every $0\le b\le\frac12$,
\[0.448\,b\ \le\ \tfrac34-u^*(b)\ \le\ 0.475\,b,\]
and $u^*(b)$ exceeds $\frac34-0.475\,b$ by less than $0.0094$. In particular,
\[0.5125\le u^*(\tfrac12)<0.5219,\qquad 0.6331\le u^*(\tfrac14)<0.6372 .\]
\end{theorem}
So each point of worst-case protection costs less than half a point of the guarantee for the favorites. In the limit \eqref{eq:law} it costs three quarters of a point.

Both sides use a new idea. For the upper limit on $u^*$, the second name sits deeper in the hard instance of \cref{thm:nec}, so that an algorithm has to pay for the unlisted arms above it first, and the arms already in place move by different amounts. For the lower limit, a sharper version of \CC\ measures the two favorites \emph{before} it searches (\cref{alg:reuse}). Their samples then count twice: they decide the contest, and they help to dismiss weak unlisted arms early. An unlisted arm that stays ahead of a favorite earns extra samples. Those samples are evidence against that favorite, which starts the contest with correspondingly fewer. The proof is in \cref{app:sixty}. Its numerical constants are verified in exact rational arithmetic. In the test of \cref{sec:cost}, \cref{alg:reuse} needs almost the same number of evaluations as \CC, so \cref{sec:exp} runs \CC. It guarantees $0.433$ at $b=\frac12$ and $0.592$ at $b=\frac14$, and it is the general algorithm: it works for every number of arms, every list and every rank profile.

\subsection{When lower ranks are worth protecting}\label{sec:when}
Suppose the winner has rank $r>m$. An algorithm that promises $g_r$ guarantees the exponent $g_rC$, while a search on the whole budget guarantees $\es/U_K$. The promise is the better guarantee when
\begin{equation}\label{eq:when}
g_r\,U_K\,\rho(\mu)>1,\qquad \rho(\mu)=\frac{C(\mu)}{\es(\mu)}.
\end{equation}
The ratio $\rho$ measures crowding. It is close to $1$ when one rival is much closer than the rest, and it reaches $(1+\sqrt{K-1})^2/4$ when all rivals are equally close. In a crowded field, a search has to spread its samples over many plausible winners, so even a vague hint is valuable. With one close rival, the search finds the right pair by itself, and a promise to lower ranks adds little to its guarantee.

Take $K=64$, one name, $b=\frac12$, and demands proportional to $1/r$. Filling the budget gives $g_r=0.333/r$, and \eqref{eq:when} says that this beats a full search when the winner's rank is below $1.13\,\rho$. This is rank $22$ in the most crowded field and rank $1$ when there is a single close rival. In the most crowded field, rank $22$ is the exact cutoff.

\begin{proposition}[Exact cutoff in the crowded field]\label{prop:cut} Let $K=64$ and let all $63$ rivals have the same gap. Run \CC\ with $m=1$, $b=\frac12$ and $g_r=u/r$, with $u$ filling the budget in \eqref{eq:suff}. Its exponent is larger than that of the search of \citet{dewasurendra2026universal} when the winner has rank $1$ to $22$, and smaller when the winner has rank $23$ to $64$.
\end{proposition}
Rule \eqref{eq:when} compares worst-case guarantees. \Cref{sec:control} tests it, and \cref{sec:rival} shows that even a wrong shortlist can be valuable when it names the closest rival.

\section{Experiments}\label{sec:exp}
The theorems are about two numbers: what an algorithm needs when the names are right, and what it needs when they are wrong. We measure these two numbers. \CC\ gets two names and runs as in \cref{alg:ch}, with \emph{strong} protection ($b=\frac12$, $u=0.433$), \emph{light} protection ($b=\frac14$, $u=0.592$) or another stated level.

\subsection{What correct names save and what wrong names cost}\label{sec:cost}
An exponent is a rate. An algorithm that attains the fraction $u$ of the two-arm exponent needs about $1/u$ times the evaluations of a test of the two names alone when the target error is small, however many other candidates there are. We therefore ask how many evaluations each rule needs to bring its error down to $5\%$.

There are 64 Gaussian arms with unit variance. The winner is $0.1$ above its closest rivals. We vary the number of rivals that are this close from 1 to 63, and put all others far below. In the first condition the two names are the winner and a close rival. In the second they are both wrong. We compare \CC\ with Sequential Halving, with the advice-free search of \citet{dewasurendra2026universal}, and with top-two sampling, a leading adaptive rule. All costs are multiples of the 1{,}082 evaluations that a test of two correct names needs.

\begin{figure}[t]\centering\includegraphics[width=\textwidth]{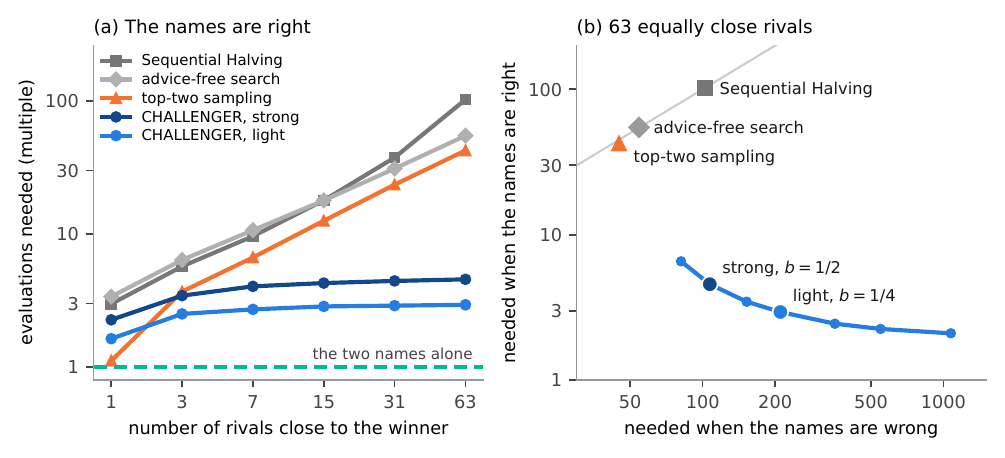}
\caption{Evaluations needed for an error of $5\%$ with 64 candidates, as a multiple of a test of two correct names. (a) The names are right. The cost of \CC\ hardly changes with the number of close rivals. (b) All 63 rivals are equally close. Each point shows what a rule needs with right names and with wrong names, so lower left is better. The blue curve is \CC\ at different protection levels $b$. The rules on the diagonal ignore the names.}\label{fig:cost}\end{figure}

\begin{table}[t]\centering\small
\caption{Evaluations needed for an error of 5\% with 64 candidates and 63 equally close rivals, as a multiple of the 1{,}082 evaluations that a test of two correct names needs. The rows in the middle ignore the names.}\label{tab:cost}
\begin{tabular}{@{}lcc@{}}\toprule
Rule & Names right & Names wrong\\\midrule
\CC, strong protection ($b=\frac12$) & 4.6 & 107 \\
\CC, light protection ($b=\frac14$) & 2.9 & 210 \\\addlinespace
Advice-free search \citep{dewasurendra2026universal} & 55 & 54 \\
Sequential Halving \citep{karnin2013almost} & 102 & 102 \\
Top-two sampling \citep{russo2020simple,shang2020fixed} & 42 & 45 \\\addlinespace
Sequential Halving, names kept until four remain & 10 & 107 \\
Top-two with a prior that knows the scores & 1.2 & 62 \\
\quad the same, others assumed one gap too high & 35 & 47 \\
\quad the same, others assumed one gap too low & 1.1 & $>400$ \\\bottomrule
\end{tabular}\end{table}

\paragraph{Correct names remove the crowd.} As the number of close rivals grows from 1 to 63, the cost of Sequential Halving grows 34-fold and that of top-two sampling 38-fold (\cref{fig:cost}(a)). The cost of \CC\ with correct names only doubles, because a single challenger stands in for the whole crowd. In the most crowded field, strong protection needs 4{,}900 evaluations, the advice-free search 59{,}000 and Sequential Halving 111{,}000 (\cref{tab:cost}). At smaller errors, the cost approaches the theoretical value $1/u$. As the target falls from $5\%$ to $0.01\%$, it drops from $4.6$ to $3.0$ with strong protection, where $1/u=2.3$, and from $2.9$ to $2.1$ with light protection, where $1/u=1.7$.

\paragraph{Wrong names cost the predicted factor.} \CC\ guarantees the share $b$ of the advice-free search bound for every prediction, so wrong names should cost a factor of $1/b$ relative to that search. We find $1.97$ for $b=\frac12$ and $3.87$ for $b=\frac14$. \emph{With strong protection, a team risks a factor of two to gain a factor of 12. With light protection, it risks a factor of four to gain a factor of 19.} Against Sequential Halving, the gain is 22-fold with strong protection, at almost no cost when the names are wrong. Against top-two sampling, the strongest rule without advice here, it is $9$-fold, at a cost of $2.4$.

\paragraph{Guarantees need no scores.} \CC\ uses only the two names, and its promises hold on every instance. A prior can use more. If it knows the score level of the unlisted arms and the size of the gap, top-two sampling needs fewer evaluations than \CC\ on both sides (\cref{tab:cost}). A ranking does not contain this information, and a guess is fragile. When the assumed level is one gap too high, most of the gain disappears. When it is one gap too low, wrong names are not corrected even at 400 times the test of the two names. Estimating the level from the data works when all rivals are equal, but when they are spread out, wrong names cost 3 to 30 times as much as with strong protection (\cref{tab:prior}).

\subsection{Sixty-four language models and an older benchmark}\label{sec:real}
We return to the team in the introduction. The arms are 64 models from the AlpacaEval~2 leaderboard \citep{dubois2024length}. An evaluation is the recorded preference of an automatic judge between the model's answer and a reference answer. There are 630 questions, every model gets them in the same random order, and none is repeated. The best arm is the model with the highest mean preference on these questions. The prediction is the win rate on the 79 questions of an older benchmark (Vicuna). The budget is 2{,}048 evaluations. A \emph{campaign} is one such problem with its own 64 models, drawn from 220 on the leaderboard, and we use 4{,}000 of them.

The benchmark's two favorites include the best model in 3{,}525 campaigns. Testing only these two never loses such a winner, but it loses all the others and errs in $11.9\%$ of campaigns. Sequential Halving finds most of the others, but it loses $8.5\%$ of the named winners and errs in $8.9\%$. \CC\ does both jobs. With light protection it loses $1\%$ of the named winners, finds $80\%$ of the others and errs in $3.3\%$.

It also has the lowest error of these three rules at budgets of 1{,}536 and 3{,}072, and when each model draws its questions independently, as in our model (\cref{tab:trade}). The table includes top-two sampling with the names as a prior. Its error depends on the prior and is $1.9\%$ for the best of the 30 that we tried.

The surer a team is of its favorites, the less protection it should buy. \Cref{sec:menu} finds the switching points on these data, and \cref{sec:control} shows when it pays to cover more than two names.

\section{Discussion}
\paragraph{Who deserves a place on the list?} One challenger is enough to represent every unlisted candidate. With two favorites, the optimal guarantee is $75\%$ of the two-arm exponent when the list contains the winner. Extending that guarantee to four favorites lowers it to $52\%$. What makes another name worth the cost? It may be the winner. It may also be the winner's closest rival, and listing it then moves the hardest comparison into the final contest.

\paragraph{Choosing a point on the frontier.} The theorems turn the question of how much to trust a prediction into a budget. The favorites cost $u/A_m$, each lower rank costs a quarter of what it is guaranteed, and worst-case protection costs its share $b$. For many candidates, and with no single lower rank taking a constant share, the guarantees fit when the total is below one and are impossible when it is above. A smaller field allows more. With 64 candidates and two names, $u=0.51$ and $b=\frac12$ fit together, although their total in \eqref{eq:law} is $1.18$ (\cref{thm:sixty}). For other lists and rank profiles, condition \eqref{eq:suff} says what \CC\ delivers.

\paragraph{Scope.} The guarantees concern exponents, so they describe small error probabilities at large budgets with $K$ fixed. The lower bounds are for Gaussian rewards, while the upper bounds also cover bounded and other sub-Gaussian rewards, such as the scores of the automatic judge in \cref{sec:real}. The theorems tell a team which guarantees it can have. To choose among them, it can look at past campaigns. These show how often the shortlist misses, which candidates it names when it does, and how crowded the field is, as rule \eqref{eq:when} needs.

\paragraph{Open problems.} (1) Find the exact frontier at every $K$. For two names out of 64, less than one percentage point remains (\cref{thm:sixty}). The step from \cref{alg:ch} to \cref{alg:reuse} shows what a sharper algorithm needs. Stage 1 of \CC\ already uses the fewest samples per arm at every step among eliminations with fixed schedules and equal samples (\cref{prop:class}), so further gains must come from letting the favorites take part in the search. (2) Find the exact price against the static oracle. \Cref{cor:price} gives its leading term with a prediction, and \cref{prop:three} its value for three arms without one. We conjecture that a contest always fails most easily when the best arm, once skipped, never returns. For four arms this would make a contest optimal (\cref{app:three}). (3) Extend the lower bounds beyond Gaussian rewards. (4) Choose the promises from past campaigns, with a guarantee that survives a change in the predictor's quality.

\paragraph{Use of AI tools.} Large language models assisted with this work, including the theory, the code and the writing. The author directed the research, made the scientific decisions, read and checked all proofs, and is responsible for the content.

\bibliographystyle{plainnat}\bibliography{refs}

\begin{thebibliography}{35}
\providecommand{\natexlab}[1]{#1}
\providecommand{\url}[1]{\texttt{#1}}
\expandafter\ifx\csname urlstyle\endcsname\relax
  \providecommand{\doi}[1]{doi: #1}\else
  \providecommand{\doi}{doi: \begingroup \urlstyle{rm}\Url}\fi

\bibitem[Ao et~al.(2026)Ao, Chen, Gao, Li, and Simchi-Levi]{ao2026llmjudges}
Ruicheng Ao, Hongyu Chen, Siyang Gao, Hanwei Li, and David Simchi-Levi.
\newblock Best arm identification with {LLM} judges and limited human.
\newblock \emph{arXiv preprint arXiv:2601.21471}, 2026.

\bibitem[Assran et~al.(2025)Assran, Bardes, Fan, Garrido, Howes,
  et~al.]{assran2025vjepa}
Mido Assran, Adrien Bardes, David Fan, Quentin Garrido, Russell Howes, et~al.
\newblock {V-JEPA} 2: Self-supervised video models enable understanding,
  prediction and planning.
\newblock \emph{arXiv preprint arXiv:2506.09985}, 2025.

\bibitem[Atsidakou et~al.(2022)Atsidakou, Katariya, Sanghavi, and
  Kveton]{atsidakou2022bayesian}
Alexia Atsidakou, Sumeet Katariya, Sujay Sanghavi, and Branislav Kveton.
\newblock Bayesian fixed-budget best-arm identification.
\newblock \emph{arXiv preprint arXiv:2211.08572}, 2022.

\bibitem[Audibert et~al.(2010)Audibert, Bubeck, and Munos]{audibert2010best}
Jean-Yves Audibert, S{\'e}bastien Bubeck, and R{\'e}mi Munos.
\newblock Best arm identification in multi-armed bandits.
\newblock In \emph{Proceedings of the Conference on Learning Theory (COLT)},
  2010.

\bibitem[Carpentier and Locatelli(2016)]{carpentier2016tight}
Alexandra Carpentier and Andrea Locatelli.
\newblock Tight (lower) bounds for the fixed budget best arm identification
  bandit problem.
\newblock In \emph{Proceedings of the Conference on Learning Theory (COLT)},
  2016.

\bibitem[Danihelka et~al.(2022)Danihelka, Guez, Schrittwieser, and
  Silver]{danihelka2022policy}
Ivo Danihelka, Arthur Guez, Julian Schrittwieser, and David Silver.
\newblock Policy improvement by planning with {Gumbel}.
\newblock In \emph{International Conference on Learning Representations
  (ICLR)}, 2022.

\bibitem[Degenne(2023)]{degenne2023existence}
R{\'e}my Degenne.
\newblock On the existence of a complexity in fixed budget bandit
  identification.
\newblock In \emph{Proceedings of the 36th Conference on Learning Theory
  (COLT)}, 2023.

\bibitem[Dewasurendra(2026)]{dewasurendra2026universal}
Pahan Dewasurendra.
\newblock The universal price of best-arm identification.
\newblock Technical report, Johns Hopkins University, 2026.
\newblock
  \url{https://andotheror.github.io/p/the-universal-price-of-best-arm-identification.pdf}.

\bibitem[Dubois et~al.(2024)Dubois, Galambosi, Liang, and
  Hashimoto]{dubois2024length}
Yann Dubois, Bal{\'a}zs Galambosi, Percy Liang, and Tatsunori~B. Hashimoto.
\newblock Length-controlled {AlpacaEval}: A simple way to debias automatic
  evaluators.
\newblock \emph{arXiv preprint arXiv:2404.04475}, 2024.

\bibitem[Garivier and Kaufmann(2016)]{garivier2016optimal}
Aur{\'e}lien Garivier and Emilie Kaufmann.
\newblock Optimal best arm identification with fixed confidence.
\newblock In \emph{Proceedings of the 29th Conference on Learning Theory
  (COLT)}, 2016.

\bibitem[Glynn and Juneja(2004)]{glynn2004large}
Peter Glynn and Sandeep Juneja.
\newblock A large deviations perspective on ordinal optimization.
\newblock In \emph{Proceedings of the 2004 Winter Simulation Conference}, 2004.

\bibitem[Goldberger(2026)]{goldberger2026fundamental}
Motti Goldberger.
\newblock Fundamental limitations of fixed-budget best-arm identification.
\newblock \emph{arXiv preprint arXiv:2607.11635}, 2026.

\bibitem[Imbens et~al.(2025)Imbens, Qin, and Wager]{imbens2025admissibility}
Guido Imbens, Chao Qin, and Stefan Wager.
\newblock Admissibility of completely randomized trials: A large-deviation
  approach.
\newblock \emph{arXiv preprint arXiv:2506.05329}, 2025.

\bibitem[Karnin et~al.(2013)Karnin, Koren, and Somekh]{karnin2013almost}
Zohar Karnin, Tomer Koren, and Oren Somekh.
\newblock Almost optimal exploration in multi-armed bandits.
\newblock In \emph{Proceedings of the 30th International Conference on Machine
  Learning (ICML)}, 2013.

\bibitem[Karnin(2016)]{karnin2016verification}
Zohar~S. Karnin.
\newblock Verification based solution for structured {MAB} problems.
\newblock In \emph{Advances in Neural Information Processing Systems 29
  (NIPS)}, 2016.

\bibitem[Kato(2025)]{kato2025minimax}
Masahiro Kato.
\newblock Minimax and {B}ayes optimal best-arm identification.
\newblock \emph{arXiv preprint arXiv:2506.24007}, 2025.

\bibitem[Kaufmann et~al.(2016)Kaufmann, Capp{\'e}, and
  Garivier]{kaufmann2016complexity}
Emilie Kaufmann, Olivier Capp{\'e}, and Aur{\'e}lien Garivier.
\newblock On the complexity of best-arm identification in multi-armed bandit
  models.
\newblock \emph{Journal of Machine Learning Research}, 17\penalty0
  (1):\penalty0 1--42, 2016.

\bibitem[Khair and Komiyama(2026)]{khair2026rethinking}
Mohamed Khair and Junpei Komiyama.
\newblock Rethinking successive rejects algorithms.
\newblock \emph{arXiv preprint arXiv:2610.22051}, 2026.

\bibitem[Komiyama et~al.(2022)Komiyama, Tsuchiya, and
  Honda]{komiyama2022minimax}
Junpei Komiyama, Taira Tsuchiya, and Junya Honda.
\newblock Minimax optimal algorithms for fixed-budget best arm identification.
\newblock In \emph{Advances in Neural Information Processing Systems
  (NeurIPS)}, 2022.

\bibitem[Komiyama et~al.(2026)Komiyama, Jang, and Honda]{komiyama2026anytime}
Junpei Komiyama, Kyoungseok Jang, and Junya Honda.
\newblock Rate-optimal design for anytime best arm identification.
\newblock \emph{arXiv preprint arXiv:2510.23199}, 2026.

\bibitem[Lykouris and Vassilvitskii(2018)]{lykouris2018competitive}
Thodoris Lykouris and Sergei Vassilvitskii.
\newblock Competitive caching with machine learned advice.
\newblock In \emph{Proceedings of the 35th International Conference on Machine
  Learning (ICML)}, 2018.

\bibitem[Markowitz(1952)]{markowitz1952portfolio}
Harry Markowitz.
\newblock Portfolio selection.
\newblock \emph{The Journal of Finance}, 7\penalty0 (1):\penalty0 77--91, 1952.

\bibitem[Nguyen et~al.(2024)Nguyen, Aouali, Gy{\"o}rgy, and
  Vernade]{nguyen2024prior}
Nicolas Nguyen, Imad Aouali, Andr{\'a}s Gy{\"o}rgy, and Claire Vernade.
\newblock Prior-dependent allocations for {B}ayesian fixed-budget best-arm
  identification in structured bandits.
\newblock \emph{arXiv preprint arXiv:2402.05878}, 2024.

\bibitem[Novikov et~al.(2025)Novikov, V{\~u}, Eisenberger, Dupont, Huang,
  et~al.]{novikov2025alphaevolve}
Alexander Novikov, Ng{\^a}n V{\~u}, Marvin Eisenberger, Emilien Dupont, Po-Sen
  Huang, et~al.
\newblock {AlphaEvolve}: A coding agent for scientific and algorithmic
  discovery.
\newblock \emph{arXiv preprint arXiv:2506.13131}, 2025.

\bibitem[Purohit et~al.(2018)Purohit, Svitkina, and
  Kumar]{purohit2018improving}
Manish Purohit, Zoya Svitkina, and Ravi Kumar.
\newblock Improving online algorithms via {ML} predictions.
\newblock In \emph{Advances in Neural Information Processing Systems
  (NeurIPS)}, 2018.

\bibitem[Qin(2022)]{qin2022open}
Chao Qin.
\newblock Open problem: Optimal best arm identification with fixed-budget.
\newblock In \emph{Proceedings of the 35th Conference on Learning Theory
  (COLT)}, 2022.

\bibitem[Russo(2020)]{russo2020simple}
Daniel Russo.
\newblock Simple {B}ayesian algorithms for best-arm identification.
\newblock \emph{Operations Research}, 68\penalty0 (6):\penalty0 1625--1647,
  2020.

\bibitem[Shang et~al.(2020)Shang, de~Heide, M{\'e}nard, Kaufmann, and
  Valko]{shang2020fixed}
Xuedong Shang, Rianne de~Heide, Pierre M{\'e}nard, Emilie Kaufmann, and Michal
  Valko.
\newblock Fixed-confidence guarantees for {B}ayesian best-arm identification.
\newblock In \emph{Proceedings of the 23rd International Conference on
  Artificial Intelligence and Statistics}, pages 1823--1832, 2020.

\bibitem[Silver et~al.(2016)Silver, Huang, Maddison, Guez, Sifre,
  et~al.]{silver2016mastering}
David Silver, Aja Huang, Chris~J. Maddison, Arthur Guez, Laurent Sifre, et~al.
\newblock Mastering the game of {Go} with deep neural networks and tree search.
\newblock \emph{Nature}, 529\penalty0 (7587):\penalty0 484--489, 2016.

\bibitem[Silver et~al.(2018)Silver, Hubert, Schrittwieser, Antonoglou, Lai,
  et~al.]{silver2018general}
David Silver, Thomas Hubert, Julian Schrittwieser, Ioannis Antonoglou, Matthew
  Lai, et~al.
\newblock A general reinforcement learning algorithm that masters chess, shogi,
  and {Go} through self-play.
\newblock \emph{Science}, 362\penalty0 (6419):\penalty0 1140--1144, 2018.

\bibitem[Simchowitz et~al.(2021)Simchowitz, Tosh, Krishnamurthy, Hsu, Lykouris,
  Dud{\'i}k, and Schapire]{simchowitz2021bayesian}
Max Simchowitz, Christopher Tosh, Akshay Krishnamurthy, Daniel Hsu, Thodoris
  Lykouris, Miroslav Dud{\'i}k, and Robert~E. Schapire.
\newblock Bayesian decision-making under misspecified priors with applications
  to meta-learning.
\newblock In \emph{Advances in Neural Information Processing Systems
  (NeurIPS)}, 2021.

\bibitem[Wang et~al.(2023)Wang, Tzeng, and Proutiere]{wang2023largedev}
Po-An Wang, Ruo-Chun Tzeng, and Alexandre Proutiere.
\newblock Best arm identification with fixed budget: A large deviation
  perspective.
\newblock In \emph{Advances in Neural Information Processing Systems 36
  (NeurIPS)}, 2023.

\bibitem[Yang et~al.(2025)Yang, Tan, and Cheung]{yang2025biased}
Le~Yang, Vincent Y.~F. Tan, and Wang~Chi Cheung.
\newblock Best arm identification with possibly biased offline data.
\newblock In \emph{Proceedings of the 41st Conference on Uncertainty in
  Artificial Intelligence (UAI), PMLR 286}, pages 4715--4730, 2025.

\bibitem[Yonezu(2026)]{yonezu2026upper}
Ryutaro Yonezu.
\newblock A 75/61 upper bound on the universal price of three-arm {Gaussian}
  best-arm identification, 2026.
\newblock Preprint, Zenodo, doi:10.5281/zenodo.22173805.

\bibitem[Zheng et~al.(2025)Zheng, Pang, Du, Liu, Jiang, and
  Lin]{zheng2025cheating}
Xiaosen Zheng, Tianyu Pang, Chao Du, Qian Liu, Jing Jiang, and Min Lin.
\newblock Cheating automatic {LLM} benchmarks: Null models achieve high win
  rates.
\newblock In \emph{International Conference on Learning Representations
  (ICLR)}, 2025.

\end{thebibliography}
\appendix
\section{Tools}\label{app:tools}
For a set of $q$ rivals with gaps $\Delta_1,\dots,\Delta_q$ let
\[I(\Delta_1,\dots,\Delta_q)=\min_{\theta}\Big[\frac{\theta^2}2+\frac12\sum_{i=1}^q\big((\Delta_i-\theta)_+\big)^2\Big],\qquad I_q(\mu)=I(\Delta_{(1)},\dots,\Delta_{(q)}).\]
The function $I$ increases in each gap. The minimizer satisfies $\theta=\sum_i(\Delta_i-\theta)_+>0$. We also write $a_q=\frac{q+1}{q\,\kappa_q}$, so that $U_K=1+\sum_{q=2}^{K-1}a_q$ and $a_1=\frac12$.

\begin{lemma}[Losing to $q$ rivals at once]\label{lem:round} Let rewards be independent and $\sigma^2$-sub-Gaussian, and let every arm have $n$ samples. The probability that all arms in a fixed set of $q$ rivals have empirical means at least that of $\ist$ is at most $\exp(-nI/\sigma^2)$, with $I$ taken at their gaps. Moreover $I\ge\frac{q}{2(q+1)}\Delta_{(1)}^2$.
\end{lemma}
\begin{proof}
Let $\theta$ be the minimizer and $\ell_i=(\Delta_i-\theta)_+$, so $\sum_i\ell_i=\theta$. On the event, $\sum_i\ell_i(\bar X_i-\bar X_{\ist})\ge0$. This variable has mean $-\sum_i\ell_i\Delta_i=-\sum_i\ell_i(\theta+\ell_i)=-(\theta^2+\sum_i\ell_i^2)=-2I$. It is sub-Gaussian with variance proxy $\frac{\sigma^2}n(\sum_i\ell_i^2+\theta^2)=2I\sigma^2/n$. The tail bound is $\exp(-\frac{(2I)^2n}{2\cdot2I\sigma^2})=\exp(-nI/\sigma^2)$. By monotonicity, $I$ is at least its value at $q$ gaps equal to $\Delta_{(1)}$. There $\theta=\frac{q}{q+1}\Delta_{(1)}$ and $I=\frac{q}{2(q+1)}\Delta_{(1)}^2$.
\end{proof}

\begin{lemma}[The oracle against a stage; \cite{dewasurendra2026universal}]\label{lem:key} For every $\mu$ and $1\le q\le K-1$, $\es(\mu)\le a_q I_q(\mu)$.
\end{lemma}
\begin{proof}
This is Theorem~3 of that report. We include a proof to keep the paper self-contained. Keep only $\ist$ and its $q$ nearest rivals. This removes constraints from the max--min problem, so $\es$ does not decrease. Let $\theta$ be the minimizer in $I_q$. Raise each gap below $\theta$ to $\theta$. This does not decrease $\es$. It also leaves $I_q$ unchanged, because the objective does not decrease anywhere and is unchanged at $\theta$. So assume $\Delta_i=\theta+\ell_i$ with $\ell_i\ge0$ and $\sum\ell_i=\theta$.

Setting all pairwise rates equal gives $2\es=\max_{0<z<\min_i\Delta_i^2}z/(1+\sum_i\phi_z(\Delta_i))$ with $\phi_z(x)=z/(x^2-z)$, which is convex for $x>\sqrt z$. The average gap is $D=\theta\frac{q+1}q$. By Jensen's inequality, $\sum_i\phi_z(\Delta_i)\ge q\,\phi_z(D)$, so $2\es$ is at most its value at $q$ equal gaps $D$, which is $D^2/\kappa_q$. By Cauchy--Schwarz, $2I_q=\theta^2+\sum\ell_i^2\ge\theta^2\frac{q+1}q=D^2\frac q{q+1}$. Hence $2\es\le\frac{q+1}{q\,\kappa_q}2I_q$.
\end{proof}

\section{Lower bounds}\label{app:nec}
\paragraph{Change of measure.} Fix the ranking $\hat r$ and an instance $x$. Let $w$ be a limit, along a subsequence of budgets, of the expected shares of samples that the arms receive on $x$. Suppose $y$ has $\ist(y)\ne\ist(x)$. The event $\{\hat\imath_B=\ist(x)\}$ has probability tending to one under $x$, by consistency, and is an error under $y$. The inequality of \citet{kaufmann2016complexity} gives
\begin{equation}\label{eq:com}
e(y;\hat r)\ \le\ \frac12\sum_iw_i(x_i-y_i)^2 .
\end{equation}

\paragraph{The two-arm exponent is a ceiling.} Given $\mu$, let $\rho>0$ be small. Obtain $x$ from $\mu$ by moving $\ist$ down and its nearest rival up by $\frac12\Delta_{(1)}+\rho$ each, which makes the rival best. If several rivals are tied, move one of them. For small $\rho$, the moved rival is above every other arm. By \eqref{eq:com} with $y=\mu$, $e(\mu;\hat r)\le\frac12(\frac12\Delta_{(1)}+\rho)^2$. Let $\rho\to0$ to get $e(\mu;\hat r)\le C(\mu)$.

\begin{proof}[Proof of \cref{thm:nec}]
The instances and the recursion follow Theorem~6 of \citet{dewasurendra2026universal}, which treats guarantee (iii) without advice. The new part is a single bound that covers the shortlist, rank and worst-case guarantees together, under any prediction.

Let $M>1$ be large, and let $x=(-\frac1M,\frac1M,-M^3,\dots,-M^K)$, whose best arm is arm 2. The ranking puts arms $1,3,\dots,m+1$ on the shortlist and arm 2 last. For $j\ge m+2$, arm $j$ has rank $K+m+1-j$, so these arms have ranks $m+1,\dots,K-1$, and the deepest arm has the best of these ranks. The algorithm sees the same ranking on every instance below.

\emph{Top pair.} Let $z$ be $x$ with arms 1 and 2 moved to $1$ and $-1$. Its best arm is on the shortlist and its smallest gap is $2$, so $C(z)=\frac12$. Its oracle exponent tends to $\frac12$ as well. Promises (i) and (iii) with \eqref{eq:com} give $\frac12\max\{u,\frac b{U_K}\}\le\frac12(w_1+w_2)(1+o(1))$ as $M\to\infty$.

\emph{Deep arms.} Let $j\ge3$, $D_j=M^{j+1/2}$ and $\alpha\in[0,1]$. Let $y$ be $x$ with arms $1,\dots,j-1$ lowered by $\alpha D_j$ and arm $j$ raised to $(1-\alpha)D_j$. Arm $j$ is best. Arms $1,\dots,j-1$ have gaps $D_j(1+o(1))$, and arms $i>j$ have gaps of at least $M^{j+1}-D_j\gg D_j$. So $C(y)=\frac{D_j^2}8(1+o(1))$ and $\es(y)=\frac{D_j^2}{2\kappa_{j-1}}(1+o(1))$. With $W=w_1+\dots+w_{j-1}$, the right side of \eqref{eq:com} is $\frac{D_j^2}2\big(W\alpha^2+w_j(1-\alpha)^2\big)(1+o(1))$. The best $\alpha$ gives $\frac{D_j^2}2\cdot\frac{Ww_j}{W+w_j}$. The promise to arm $j$ is $p_j$ times the ceiling, and promise (iii) also applies, so
\[\frac{Ww_j}{W+w_j}\ \ge\ \max\Big\{\frac{p_j}4,\frac b{U_K\kappa_{j-1}}\Big\}-o(1)=d_j-o(1),\qquad\text{hence}\qquad w_j\ge\frac{d_jW}{W-d_j}-o(1).\]
The map $W\mapsto W+\frac{d_jW}{W-d_j}$ does not decrease for $W\ge2d_j$. This holds from the start, because $W\ge\max\{u,b/U_K\}-o(1)$ while $d_j\le\max\{\frac u4,\frac b{U_K\kappa_2}\}$ and $\kappa_2>5$. Induction on $j$ gives $1\ge\sum_iw_i\ge W_K-o(1)$. Let $M\to\infty$. This proves (b).

For (a), the map $W\mapsto W+\frac{dW}{W-d}$ is also nondecreasing in $d$. For $3\le j\le m+1$ we have $d_j\ge\frac u4$, and if $W_{j-1}\ge\frac u4R_{j-1}$, then $W_j\ge\frac u4\big(R_{j-1}+\frac{R_{j-1}}{R_{j-1}-1}\big)=\frac u4R_j$. Since $W_2\ge u=\frac u4R_2$, this gives $W_{m+1}\ge\frac u4R_{m+1}=\frac u{A_m}$. For $j\ge m+2$ use $W_j\ge W_{j-1}+d_j$.
\end{proof}
The identity $A_m=4/R_{m+1}$ holds because $\frac{4}{R+R/(R-1)}=\frac4R-\frac4{R^2}=A-\frac{A^2}4$ for $A=4/R$.

\begin{proof}[Proof of \cref{thm:short,thm:free}, upper bounds on $u$] With $g=0$ and $b=0$, \cref{thm:nec} gives $u\le A_m$. Without advice, every arm carries the promise $u$. Apply the recursion with $d_j=\frac u4$ for all $3\le j\le K$. It gives $\frac u4R_K\le1$, that is, $u\le A_{K-1}$.
\end{proof}

\section{The contest}\label{app:contest}
Recall \eqref{eq:R}. We use the following facts. By induction $R_q\ge q+2$, so $1<v_q\le\frac43$ for $q\ge3$. Also $1-\frac1{v_q}=\frac1{R_{q-1}}$ and $R_q=R_{q-1}v_q$ for $q\ge3$. The number of samples per unit telescopes:
\begin{equation}\label{eq:tele}
q\,v_q+\sum_{i=2}^{q-1}i\,(v_i-v_{i+1})=2v_2+\sum_{i=3}^{q}v_i=R_q\qquad(q\ge2).
\end{equation}

\begin{proposition}[Contest]\label{prop:contest} Let $n\ge2$ arms have independent $\sigma^2$-sub-Gaussian rewards, a unique best arm, and smallest gap $\Delta$. Run the contest of \cref{sec:short} with $\ell_q=\lfloor v_qH\rfloor$ for a scale $H>0$. It uses at most $R_nH$ samples, and as $H\to\infty$ the probability that it does not return the best arm is at most $\exp\{-(1-o(1))\frac{H\Delta^2}{2\sigma^2}\}$.
\end{proposition}
With a contest budget $T$ and $H=T/R_n$, the exponent per sample is $\frac{\Delta^2}{2R_n}=\frac4{R_n}\cdot\frac{\Delta^2}8$, which is $A_{n-1}C$ for unit variance.

\begin{proof}
The budget is $2\ell_2+\sum_{q=3}^n\ell_q\le R_nH$ by \eqref{eq:tele}.

\emph{Step 1: total deviation.} Generate each arm's reward sequence in advance. Shift all means by the second-highest true mean and divide by $\Delta$. The best arm $i$ then has mean $1$ and every rival has mean at most $0$. Measure sample counts in units of $H$, and let $X_k(c)$ be the mean of the first $cH$ rewards of arm $k$. For a way of cutting a prefix of arm $k$'s first $\ell_2$ rewards into one or two consecutive blocks, consider the energy $\sum_I\frac{|I|}H(\bar X_{k,I}-\mu_k)^2$, where $|I|$ is the number of rewards in block $I$ and $\bar X_{k,I}$ their mean. Let $E_k$ be the largest of these energies over all cuts. For fixed cuts, one for each arm, $H\Delta^2/\sigma^2$ times the sum of the energies is a sum of at most $2n$ independent terms $Z^2$ with $Z$ $1$-sub-Gaussian. Each satisfies $\E e^{tZ^2/2}\le(1-t)^{-1/2}$ for $0<t<1$. There are at most $(2H+1)^{2n}$ choices of cuts. So
\[\Pb\Big(\sum_kE_k\ge y\Big)\le(2H+1)^{2n}(1-t)^{-n}e^{-tyH\Delta^2/(2\sigma^2)} .\]
This is a union bound over the choices of cuts, applied to the sum at fixed cuts, since each $E_k$ is a maximum over finitely many of them. Letting $t\to1$ slowly, it is enough to show that \emph{every error requires $\sum_kE_k\ge1-O(1/H)$}, with a constant that depends only on $n$. This is a statement about fixed sequences, so no conditioning on the adaptive decisions is needed.

Consider an error. If $\sum_kE_k\ge1$ there is nothing to show, so let $\sum_kE_k<1$. Put $e=E_i<1$, $p_k=E_k/(1-e)$ for rivals $k$, and $\pi(d)=1-\frac1d$. We show that $\sum_{k\ne i}p_k\ge1-O(1/H)$. Then $\sum_kE_k=e+(1-e)\sum_{k\ne i}p_k\ge1-O(1/H)$, as required. To keep the formulas readable we drop the $O(1/H)$ terms, which come from rounding and from comparisons made one sample before an update.

\emph{Step 2: two inequalities.} All counts are at least $v_n\ge1$. Suppose that a rival $k$ is at least level with the best arm at some time, $X_k(c)\ge X_i(d)$. Since $d(X_i(d)-1)^2\le e$, we have $X_k(c)\ge1-\sqrt{e/d}>0$, and $\mu_k\le0$, so $E_k\ge c(1-\sqrt{e/d})^2$. The identity $(1-\sqrt{e/d})^2-(1-e)\pi(d)=(\sqrt e-1/\sqrt d)^2$ gives the \emph{direct comparison}
\begin{equation}\label{eq:direct} p_k\ge c\,\pi(d).\end{equation}
Suppose in addition that another rival $l$ was at least level with $k$ at an earlier time, $X_l(f)\ge X_k(g)$ with $g\le c$. Let $\tau=\frac1{c(1/f+1/g)}\in[0,1]$. The combination $X_k(c)+\tau(X_l(f)-X_k(g))$ is at least $1-\sqrt{e/d}$, while its mean $(1-\tau)\mu_k+\tau\mu_l$ is at most $0$. It is a linear function of two blocks of arm $k$ and one block of arm $l$. By Cauchy--Schwarz its squared deviation is at most $(E_k+E_l)\big(\frac1c-\frac{2\tau}c+\tau^2(\frac1f+\frac1g)\big)$. Inserting $\tau$ and using $f,g\ge1$ gives the \emph{earlier comparison}
\begin{equation}\label{eq:earlier} p_k+p_l\ \ge\ \Big(c+\frac1{1/f+1/g-1/c}\Big)\pi(d)\ \ge\ \big(c+\tfrac12\big)\pi(d).\end{equation}

\emph{Step 3: the best arm is sampled in every round.} Its final count is $v_2=2$, and $\pi(2)=\frac12$. Let $j\ne i$ be the final leader, with final count $c$. If $j$ was also sampled in every round, $c=2$ and \eqref{eq:direct} gives $p_j\ge1$. Otherwise some round skipped $j$. At least two arms are sampled in each round, so a rival $l\ne j$ was sampled in it and was level with $j$ or ahead. By \eqref{eq:earlier} with $f,g\ge1$, $p_j+p_l\ge\frac12\big(c+\frac c{2c-1}\big)\ge1$, because $c+\frac c{2c-1}$ equals $2$ at $c=1$ and does not decrease for $c\ge1$.

\emph{Step 4: the best arm is skipped; counting samples.} Let the first round that skips $i$ belong to the stage that samples the top $r-1$ arms, so $3\le r\le n$. Put $h=v_r$ and $R=R_{r-1}$, so $\pi(h)=\frac1R$. When that stage begins, $i$ has count $h$. For $2\le q\le r-1$ let $l_q$ be the length of time for which $i$ is sampled in the stage with $q$ leaders, and let
\[a=h+\sum_{q=2}^{r-1}l_q,\qquad S=\sum_{q=2}^{r-1}q\,l_q .\]
Here $a\le2$ is the final count of $i$, and $S$ is the number of samples taken, from this stage on, in rounds that include $i$. Let $\mathcal D$ contain the final leader $j$ and every rival that is sampled in a round that skips $i$. Then $|\mathcal D|\ge r-1$. For $k\in\mathcal D\setminus\{j\}$ consider the last round that skips $i$ and samples $k$, and for $j$ consider the final decision. At that time $k$ is at least level with $i$. Let $c_k$ and $d_k$ be the counts of $k$ and $i$ then, let $u_k$ be the count of $k$ when the stage with $r-1$ leaders began, and let $P_k$ be the number of samples of $k$ taken in rounds that skip $i$. Then
\begin{equation}\label{eq:count} c_k\ge u_k+P_k,\qquad d_k\ge h,\qquad d_j=a,\qquad \sum_{k\in\mathcal D}P_k=R-(r-1)h-S .\end{equation}
The last identity holds because the samples taken from this stage on number $\sum_{q=2}^{r-1}q(v_q-v_{q+1})=R-(r-1)h$ by \eqref{eq:tele}.

\emph{Step 5: exactly $r-1$ rivals in $\mathcal D$.} Then $\mathcal D\cup\{i\}$ has $r$ elements. Consider an earlier round, which samples $q\ge r$ arms, including $i$. The number of sampled arms outside $\mathcal D\cup\{i\}$ is at least $r-1$ minus the number of sampled arms in $\mathcal D$, which is the number of skipped arms in $\mathcal D$. So we can assign to each skipped $k\in\mathcal D$ its own sampled arm $l\notin\mathcal D\cup\{i\}$, which was level with $k$ or ahead. Let $m_{kl}$ be the total time for which $l$ is assigned to $k$. Then $\sum_lm_{kl}=h-u_k$, and all row and column sums are at most $h-v_n\le\frac13$. For each $m_{kl}>0$, \eqref{eq:earlier} gives
\[\big[p_k-c_k\pi(d_k)\big]+p_l\ \ge\ \tfrac12\pi(d_k),\]
and the bracket is nonnegative by \eqref{eq:direct}. Multiply by $2m_{kl}$ and sum. Each bracket and each $p_l$ gets a total weight of at most $\frac23$. Hence
\[\sum_{k\ne i}p_k\ \ge\ \sum_{k\in\mathcal D}\big(c_k+h-u_k\big)\pi(d_k)\ \ge\ \sum_{k\in\mathcal D}(h+P_k)\pi(d_k)\ \ge\ \frac{R-S}R+h\big(\pi(a)-\pi(h)\big),\]
where the last step uses $\pi(d_k)\ge\frac1R$, $d_j=a$ and \eqref{eq:count}.

\emph{Step 6: at least $r$ rivals in $\mathcal D$.} Use \eqref{eq:direct} with $u_k\ge1$:
\[\sum_{k\ne i}p_k\ \ge\ \sum_{k\in\mathcal D}(1+P_k)\pi(d_k)\ \ge\ \frac{R-S}R+\frac{r-(r-1)h}R+\pi(a)-\pi(h).\]
The second term is nonnegative, because $h=\frac R{R-1}$ and $R\ge r+1$. For $r=3$ we have $h=\frac43$ and $R=4$, so it equals $\frac1{12}$. This is at least $(h-1)(\pi(a)-\pi(h))$, since $\pi(a)-\pi(h)\le\frac12-\frac14$.

\emph{Step 7: conclusion.} Let $\beta=h$ if $r=3$ and $\beta=1$ otherwise. In both cases
\[\sum_{k\ne i}p_k\ \ge\ 1-\frac SR+\beta\big(\pi(a)-\pi(h)\big),\qquad \pi(a)-\pi(h)=\frac1h-\frac1a\ \ge\ \sum_{q=2}^{r-1}\frac{l_q}{v_{q+1}v_q}.\]
The last inequality holds because the count of $i$ is at most $v_{q+1}$ before the stage with $q$ leaders and at most $v_q$ after it. It remains to check that $q\,v_{q+1}v_q\le\beta R$ for $2\le q\le r-1$. For $q\ge3$, $R_q\ge q+1$ gives $v_{q+1}=1+\frac1{R_q-1}\le\frac{q+1}q$, and $R_{q-1}\ge q+1$ gives $(q+1)v_q\le R_{q-1}v_q=R_q\le R$. For $q=2$, $2v_3v_2=\frac{16}3$. If $r=3$, this equals $hR$. If $r\ge4$, then $R\ge R_3=\frac{16}3$. So $\beta(\pi(a)-\pi(h))\ge\frac SR$ and $\sum_{k\ne i}p_k\ge1$, up to $O(1/H)$. This is the bound that we need.
\end{proof}

\begin{proof}[Proof of \cref{thm:short,thm:free}, algorithms] If $m\le K-2$, sample the $K-m$ unlisted arms equally with $\lfloor\sqrt B\rfloor$ samples in total and let the challenger be the best of them. If $m=K-1$, the challenger is the only unlisted arm. Run the contest among the $m+1$ finalists on fresh samples with $H=(B-\lfloor\sqrt B\rfloor)/R_{m+1}$. Suppose the best arm is on the shortlist. Whatever the challenger is, the best arm is a finalist and its smallest gap among the finalists is at least $\Delta_{(1)}$. By \cref{prop:contest}, the exponent is at least $\frac{\Delta_{(1)}^2}{2R_{m+1}}=A_mC(\mu)$. If the best arm is unlisted, it becomes the challenger with probability tending to one, and then wins with probability tending to one. So the algorithm is consistent. Without advice, run the contest among all $K$ arms with $H=B/R_K$.
\end{proof}

\paragraph{Simpler contests.} The table in \cref{sec:short} compares two simpler rules for $n=m+1$ finalists. With equal samples, the best arm loses when one rival beats it, which has exponent $\frac{\Delta^2}{4n}=\frac2n\cdot\frac{\Delta^2}8$. With permanent elimination in fixed stages, the arm dropped when $q$ rivals remain needs $(1+\frac1q)\frac u4B$ samples to be protected at $u\frac{\Delta^2}8$, by \cref{lem:round}. The total is $\frac u4\big(n+1+\sum_{q=1}^{n-1}\frac1q\big)B$, which gives $u=4/(m+2+\sum_{q=1}^m\frac1q)$.

\paragraph{Numerical check.} For a fixed history, the least total deviation that is compatible with an error is a quadratic program. We solved it for about $86{,}000$ histories with three to six finalists. The smallest value was $1$ up to numerical precision, as the proof requires.

\section{The contest against the static oracle}\label{app:three}
Here $K=3$ and there is no advice. Let $h=2(\sqrt2-1)$. Since $\kappa_2=3+2\sqrt2$, we have $h=\frac4{\kappa_2-1}$ and $\frac h{4+h}=3-2\sqrt2$. Counts are in units of $H$, so the contest gives each arm $h$, runs $2-h$ units of rounds with two leaders, and has total budget $4+h$. Write $\Delta_1\le\Delta_2$ for the two gaps.

\begin{proof}[Proof of \cref{prop:three}, lower bound]
Suppose that an algorithm has exponent at least $\es/c$ on every instance. It is consistent. Use the instances from the proof of \cref{thm:nec} with $K=3$, and let $W=w_1+w_2$. The top pair gives $W\ge\frac1c$. The deep arm gives $\frac{Ww_3}{W+w_3}\ge\frac1{c\kappa_2}$, and since $w_1+w_2+w_3=1$ this reads $W(1-W)\ge\frac1{c\kappa_2}$. If $c\ge2$ there is nothing to show. Otherwise $W\ge\frac1c>\frac12$, where $W(1-W)$ decreases, so $\frac1c(1-\frac1c)\ge\frac1{c\kappa_2}$. Hence $\frac1c\le1-\frac1{\kappa_2}=2(\sqrt2-1)$.
\end{proof}

\begin{lemma}\label{lem:three} For three arms, $8\es(\mu)\le\min\{\Delta_1^2,\ (\Delta_1+\Delta_2)^2/\kappa_2\}$.
\end{lemma}
\begin{proof}
The first bound is $\es\le C$. For the second, use the formula for $2\es$ in the proof of \cref{lem:key}. By convexity, $2\es$ is at most its value at two gaps equal to $\frac12(\Delta_1+\Delta_2)$, which is $\frac{(\Delta_1+\Delta_2)^2}{4\kappa_2}$.
\end{proof}

\begin{proof}[Proof of \cref{prop:three}, algorithm]
Define the energies $E_k$ as in Step 1 of the proof of \cref{prop:contest}, but without rescaling the means. By the same union bound, with probabilities now of the form $\exp\{-(1-o(1))\frac{yH}2\}$ for $\sum_kE_k\ge y$, it is enough to show that every error requires
\begin{equation}\label{eq:three}\textstyle\sum_kE_k\ \ge\ \min\{\Delta_1^2,\ (\Delta_1+\Delta_2)^2/\kappa_2\}-O(1/H).\end{equation}
Then \cref{lem:three} gives the exponent $4\es$ per unit $H$, which is $\frac{4}{4+h}\es=2(\sqrt2-1)\es$ per sample. We drop the $O(1/H)$ terms as before.

We use one inequality. Let $L$ be a linear combination of block means, with coefficient $a_I$ on a block of length $|I|$ in units of $H$, and with mean $-\delta<0$. If $L\ge0$, then by Cauchy--Schwarz
\begin{equation}\label{eq:lin}\textstyle\sum_kE_k\ \ge\ \delta^2/V,\qquad V=\sum_Ia_I^2/|I| .\end{equation}
Let $i$ be the best arm, $j$ the arm returned in error and $l$ the third arm. All counts are in $[h,2]$, and the final counts add up to $4+h$.

\emph{Case 1: the best arm is sampled in every round.} Its final count is $2$. Let $c$ be the final count of $j$. If $c=2$, take $L=X_j(2)-X_i(2)$. Then $V=1$ and $\delta=\Delta_j\ge\Delta_1$. If $c<2$, consider the last round that skips $j$, when $j$ has count $g\le c$. After it, $l$ is never sampled again, so $l$ has its final count $f=2+h-c$, and $X_l(f)\ge X_j(g)$. Take
\[L=X_j(c)-X_i(2)+\tau\big(X_l(f)-X_j(g)\big),\qquad \tau=\frac1{c(1/f+1/g)}\in(0,1].\]
Its mean is $-(1-\tau)\Delta_j-\tau\Delta_l\le-\Delta_1$. The blocks are $[0,g]$ and $(g,c]$ for $j$, $[0,2]$ for $i$ and $[0,f]$ for $l$. They give
\[V=\frac12+\frac1c-\frac1{c^2(1/f+1/g)}\ \le\ \frac12+\frac1c-\frac1{c^2(1/f+1/h)} .\]
The right side is at most $1$ exactly when $c(2-c)(f+h)\le2fh$. With $s=2-c\in[0,2-h]$ and $f=h+s$, this is $s^3-(2-2h)s^2-2hs+2h^2\ge0$. The left side equals $s(s-1)^2+\big[2hs^2-(1+2h)s+2h^2\big]$. The bracket is positive, because its discriminant $(1+2h)^2-16h^3$ is negative. So $V\le1$ and $\sum_kE_k\ge\Delta_1^2$.

\emph{Case 2: some round skips the best arm.} Consider the last such round. Let $d\ge h$ be the count of $i$ in it, and $a\ge d$ the final count of $i$. The round samples $l$, with count $f$ say, so $X_l(f)\ge X_i(d)$. At the end, $X_j(c)\ge X_i(a)$ for the final count $c$ of $j$. Rounds that skip $i$ sample both rivals and take $2-a$ units in total, so $c,f\ge2+h-a$. Take
\[L=\big(X_j(c)-X_i(a)\big)+\big(X_l(f)-X_i(d)\big),\]
with mean $-(\Delta_1+\Delta_2)$. The blocks $[0,d]$ and $(d,a]$ of $i$ have coefficients $-(1+\frac da)$ and $-\frac{a-d}a$, so
\[V=\frac1c+\frac1f+\frac1d+\frac3a\ \le\ \frac2{2+h-a}+\frac1h+\frac3a .\]
The right side is convex in $a\in[h,2]$. At $a=h$ it is $1+\frac4h=\kappa_2$, and at $a=2$ it is $\frac3h+\frac32=\frac{3\kappa_2+3}4<\kappa_2$. So $V\le\kappa_2$ and $\sum_kE_k\ge(\Delta_1+\Delta_2)^2/\kappa_2$. This proves \eqref{eq:three}.
\end{proof}
Both cases are tight: the first with a single close rival, and the second with two rivals at the same gap, where the cheapest error skips the best arm in every round after the first stage. As a numerical check, we computed the cheapest error for every history of up to six blocks at eight gap ratios. The smallest ratio to the bound of its case was $1$ up to numerical precision, in both cases.

\paragraph{Four or more arms.} Let $C_2=1$ and $C_j=C_{j-1}+\frac{C_{j-1}}{\kappa_{j-1}C_{j-1}-1}$. Theorem~6 of \citet{dewasurendra2026universal} shows that no algorithm can guarantee more than $\es/C_K$. For $K=3$, the contest attains this bound. For $K\ge4$, we show that the bound is not tight.
\begin{proposition}\label{prop:four} For every $K\ge4$ there is an $\eps>0$ such that no algorithm without advice has exponent at least $(1-\eps)\,\es(\mu)/C_K$ on every instance.
\end{proposition}
\begin{proof}
First suppose that an algorithm attains $\es/C_K$ on every instance. Use the instance $x$ and the limiting shares $w$ from the proof of \cref{thm:nec}, and let $W_j=w_1+\dots+w_j$. That proof with $d_j=\frac1{C_K\kappa_{j-1}}$ gives $W_2\ge\frac1{C_K}$ and $W_j\ge W_{j-1}+\frac{d_jW_{j-1}}{W_{j-1}-d_j}$. If all of these are equalities, then $W_j=C_j/C_K$ and $W_K=1$. The right side is strictly increasing in $W_{j-1}$, and $W_K=1$, so they are all equalities.

Now lower arm 3 by more than arms 1 and 2. With $D=M^{9/2}$, lower arms 1 and 2 by $\alpha D$, lower arm 3 by $(\alpha+\gamma)D$, and raise arm 4 to $(1-\alpha)D$. Arm 4 is best, its gaps to arms 1, 2 and 3 are $D$, $D$ and $(1+\gamma)D$ to leading order, and all other gaps are much larger. By \eqref{eq:com},
\[C_2\alpha^2+(C_3-C_2)(\alpha+\gamma)^2+(C_4-C_3)(1-\alpha)^2\ \ge\ 2\es(1,1,1+\gamma),\]
where $\es(1,1,1+\gamma)$ is the static oracle exponent for these three gaps. At $\gamma=0.07$ and $\alpha=0.1$, the left side is below $0.1381$. The formula for $2\es$ in the proof of \cref{lem:key} with $z=0.38$ shows that the right side is at least
\[\frac{0.38}{1+2(0.38/0.62)+0.38/(1.07^2-0.38)}\ >\ 0.1395,\]
a contradiction.

If algorithms attained $(1-\eps)\es/C_K$ for arbitrarily small $\eps$, their limiting shares would have a limit point as $\eps\to0$. It satisfies all the inequalities above with $\eps=0$, which is the same contradiction.
\end{proof}
Call the worst ratio of $\es$ to the exponent of an algorithm its price. For four arms, optimizing over the shares and over $\gamma$ raises the lower bound on the price from $C_4=1.3578$ to $1.3597$, computed numerically. A contest with stage counts $0.6103$, $0.8284$ and $2$ has the same price, $1.3597$, on every failure in which the best arm, once skipped, never returns and its nearest rivals stay ahead. In a search over block histories with optimized gaps, we found no cheaper error. We conjecture that there is none, for any contest. Then this contest is optimal for four arms.

\section{The algorithm with all three promises}\label{app:suff}
\begin{lemma}[The schedule is valid]\label{lem:sched} In Stage 1, neither $x_t$ nor the number $t+q_t$ of arms that have entered decreases with $t$.
\end{lemma}
\begin{proof}
Write $F_t(q)=(1+\frac1q)\max\{\frac{\lambda_{t+q}}4,\frac c{\kappa_q}\}$ and $f_t(E)=F_t(E-t)$. For $q\le N-t-1$, $F_{t+1}(q)\ge F_t(q+1)$, because both ask about the same arm $\lambda_{t+1+q}$ while $1+\frac1q$ and $\frac1{\kappa_q}$ decrease in $q$. Hence $x_{t+1}\ge x_t$.

Let $E<E'$ be two endpoints that are both available at step $t+1$. We claim that $f_t(E')/f_t(E)$ does not increase in $t$. The factor $1+\frac1q$ is log-convex in $q$, so moving from $q$ to $q-1$ increases it by a larger factor at the smaller $q$, which belongs to $E$. The same is true for $\frac1{\kappa_q}$, because $\ln(1+\sqrt q)$ is concave. The maximum with the constant $\lambda_E$ preserves this: $\max\{\lambda,\eta y\}/\max\{\lambda,y\}$ with $\eta\ge1$ increases in $y$ and in $\eta$ and decreases in $\lambda$, and $E'$ has the larger demand, the smaller $y$ and the smaller $\eta$. So if $E'=t+q_t$ is a minimizer at step $t$, no smaller endpoint is strictly better at step $t+1$, and the largest minimizer does not move back.
\end{proof}

\begin{proof}[Proof of \cref{thm:suff}]
\emph{Budget.} One arm leaves at each step of Stage 1 with at most $x_tB$ samples. The challenger has at most $x_{N-1}B=\frac12\max\{g_{m+1},c\}B$ samples, rounded down, which by assumption is at most $\ell_{m+1}$. So the challenger's samples are part of the contest budget, which is at most $R_{m+1}\frac{uB}4=\frac{uB}{A_m}$. The total is at most $B$.

\emph{The best arm is unlisted and is lost in Stage 1.} Let it have demand $\lambda$ and be dropped at step $t$. It has entered, so $\lambda_{t+q_t}\ge\lambda$. Some set of $q_t$ rivals is at least level with it when every present arm has $\lfloor x_tB\rfloor$ samples. By \cref{lem:round} and a union bound over the finitely many sets, the exponent is at least $x_tI_{q_t}(\mu)$. On the one hand, this is at least
\[\Big(1+\frac1{q_t}\Big)\frac{\lambda}4\cdot\frac{q_t}{2(q_t+1)}\Delta_{(1)}^2=\lambda C(\mu).\]
On the other hand, by \cref{lem:key}, it is at least $\big(1+\frac1{q_t}\big)\frac c{\kappa_{q_t}}I_{q_t}(\mu)=c\,a_{q_t}I_{q_t}(\mu)\ge c\,\es(\mu)=b\,\es(\mu)/U_K$.

\emph{The best arm is lost in the contest.} For each possible challenger $k$, the result of the contest is a function of the reward sequences of the $m+1$ finalists, since each finalist's samples are a prefix of its sequence. The samples that $k$ received in Stage 1 are simply the start of its prefix. So the probability that the contest is lost is at most the sum over $k$ of the probability in \cref{prop:contest} with $H=\frac{uB}4$. There are at most $K-m$ terms, and the exponent is at least $\frac{u\Delta_{(1)}^2}8=uC(\mu)$. No independence between the stages is needed.

\emph{Promises.} If the best arm is on the shortlist, only the contest can lose it, so (i) holds. Also $\frac b{U_K}\le\frac12v_{m+1}u\le u$ and $\es\le C$, so (iii) holds. If it is unlisted, the exponent is at least the smaller of $uC$ and the larger of $g_rC$ and $b\es/U_K$, which gives (ii) and (iii). Since $c>0$, all exponents are positive, and the algorithm is consistent.

\emph{The bound on $J$.} Let $1\le h\le N-1$. For $t\le N-1$ let $\hat q_t$ be the largest $q\in\{1,\dots,N-t\}$ with $\frac{\lambda_{t+q}}4\le\frac c{\kappa_q}$, or $0$ if there is none. The endpoint $t+\hat q_t$ does not decrease in $t$. For $t\le N-h$ let $q'_t=\max\{\hat q_t,h\}$. Then $E'_t=t+q'_t$ does not decrease in $t$ either. We bound $x_t$ by $F_t$ at $q'_t$ or $q'_t+1$.

View the sequence $q'_1,q'_2,\dots,q'_{N-h}=h$ as a walk on levels. From $t$ to $t+1$ the walk goes down one level, and then up one level for each arm that is added to the endpoint. Consider the last visit of the walk to each level $q$. If $q=\hat q_t$, then $x_t\le(1+\frac1q)\frac c{\kappa_q}=c\,a_q$. Different levels give different terms, so these visits contribute at most $c\sum_{q=h}^{N-1}a_q$. The last visit to level $h$ can have $\hat q_t<h$; then $x_t\le F_t(h)$ is at most $c\,a_h$ or at most $(1+\frac1h)\frac{\lambda_N}4\le\frac12g_{m+1}$. Every other visit, say at time $t$ to level $q$, is followed by a later return to level $q$. Match it with the first later up-step from $q-1$ to $q$. Different visits are matched with different arms, and the matched arm $j$ has index $j\ge E'_t+1$. If $\hat q_t\ge h$, the endpoint $E'_t+1$ violates the condition that defines $\hat q_t$, so $x_t\le F_t(q+1)=(1+\frac1{q+1})\frac{\lambda_{E'_t+1}}4\le(1+\frac1h)\frac{\lambda_j}4$. If $\hat q_t<h$, then $x_t\le F_t(h)=(1+\frac1h)\frac{\lambda_{t+h}}4\le(1+\frac1h)\frac{\lambda_j}4$. So these visits contribute at most $\frac14(1+\frac1h)\sum_{r>m}g_r$. Finally, the $h-1$ steps with $t>N-h$ satisfy $x_t\le x_{N-1}=\frac12\max\{g_{m+1},c\}$. Together,
\[J(g,b)\le c\sum_{q=1}^{K-2}a_q+\frac14\Big(1+\frac1h\Big)\sum_{r>m}g_r+\frac h2\max\{g_{m+1},c\},\]
and $\sum_{q=1}^{K-2}a_q\le U_K-\frac12$, because $a_1=\frac12$. Since $c=b/U_K$, the first term is at most $b$.
\end{proof}

\begin{proposition}[Stage 1 is optimal at every step among fixed schedules]\label{prop:class} Consider designs for $N\ge2$ unlisted arms that fix in advance which arms enter at each step and how many samples each present arm has at that step, equal across present arms, and that drop the arm with the lowest mean at every step until one arm is left. Suppose that, with sample sizes that grow linearly in $B$, the design loses arm $i$ with exponent at least $\max\{\lambda_iC(\mu),\,c\,\es(\mu)\}$ whenever $i$ is best among all arms, for every $i$ and every $\mu$. Then the number of samples per present arm at step $t$ is at least $x_tB-o(B)$.
\end{proposition}
\begin{proof}
Fix a step $t$. Let $E$ arms have entered by then, so $q+1=E-t+1$ are present, each with $n_t$ samples. Among the $E$ arms, some arm $i$ has demand at least $\lambda_E$. For $t'<t$, at least $t'+1$ arms have entered by step $t'$, since two must be present. So one can choose, step by step, an arm other than $i$ to be dropped at each of the steps $1,\dots,t-1$. Call these $t-1$ arms expendable, and let $\mathcal E$ be the other $q+1$ arms that have entered by step $t$. The set $\mathcal E$ contains $i$.

Consider the instance in which $i$ has mean $\Delta$, the other $q$ arms of $\mathcal E$ have mean $0$, and all remaining arms have mean $-M$. Change it so that $i$ has mean $\frac\Delta{q+1}$ and the other $q$ arms of $\mathcal E$ have mean $\frac\Delta{q+1}+\rho$ for a small $\rho>0$. Under the changed instance, an expendable arm is present at every step before $t$, and its mean is below those of $\mathcal E$. As $B$ grows, with probability tending to one only expendable arms are dropped before step $t$, and then $i$ is dropped at step $t$. This is an error in the original instance. The change of measure can be stopped at step $t$, when no arm of $\mathcal E$ has more than $n_t$ samples. As $\rho\to0$ its cost is
\[n_t\Big[\frac12\Big(\frac{q\Delta}{q+1}\Big)^2+\frac q2\Big(\frac\Delta{q+1}\Big)^2\Big]=n_t\,\frac{q\,\Delta^2}{2(q+1)}.\]
As $M\to\infty$, $\es\to\frac{\Delta^2}{2\kappa_q}$, while $C=\frac{\Delta^2}8$. So $\frac{n_t}B\ge(1+\frac1q)\max\{\frac{\lambda_E}4,\frac c{\kappa_q}\}-o(1)\ge x_t-o(1)$.
\end{proof}

\begin{proof}[Proof of \cref{prop:cut}] Let the rivals have mean $0$ and the winner mean $\Delta$. We state all exponents in units of $C=\Delta^2/8$.

\emph{Plain search.} It drops one arm at a time, with $a_qB/U_K$ samples per arm when $q$ rivals are left. By \cref{lem:round,lem:key} its exponent is at least $\es/U_K$, which is $P=4/(U_{64}\kappa_{63})=0.014793$. This is also an upper bound. In the first round, move the winner to just below $\frac\Delta{64}$ and all rivals to $\frac\Delta{64}$. The winner is then dropped first with probability tending to one. This change costs $\frac{a_{63}}{U_{64}}\cdot\frac{63}{2\cdot64}\Delta^2=\frac{\Delta^2}{2\,U_{64}\kappa_{63}}$ per unit of budget, which is $P$.

\emph{Ranks $1$ to $22$.} By \cref{thm:suff} the exponent of \CC\ is at least $u/r$, with $u=0.332793$. At $r=22$ this is $0.015127>P$.

\emph{Ranks $23$ to $64$.} At step $t=12$ of Stage 1, the schedule has admitted exactly the arms of ranks $23$ to $64$. Then $q_{12}=30$ rivals remain, and $x_{12}=0.0037379$. Let the winner have one of these ranks. As in the proof of \cref{prop:class}, choose an arm other than the winner to be dropped at each of the steps $1,\dots,11$, and move the other $31$ entrants, including the winner, to $\frac\Delta{31}$, with the winner slightly lower. With probability tending to one, the winner is dropped at step $12$. The cost is $x_{12}\cdot\frac{30}{2\cdot31}\Delta^2$ per unit of budget, which is $4\cdot\frac{30}{31}x_{12}=0.014469<P$.
\end{proof}

\section{The frontier at 64 arms}\label{app:sixty}
This section proves \cref{thm:sixty}. Throughout, $K=64$, there are two names, $g=0$, $c=b/U_K$, and notation is local. The two scripts named below are part of the accompanying code (ancillary files). We call the two listed arms the \emph{favorites} and the other $62$ arms the \emph{outsiders}. At $b=0$, \cref{thm:short} gives $u^*(0)=\frac34$, so let $b>0$.

\subsection{The upper bound}
For positive gaps $d=(d_1,\dots,d_q)$ write
\begin{equation}\label{eq:Q}
\mathcal Q(d)=2\es(d)=\max_{0<z<\min_id_i^2}\frac z{1+\sum_iz/(d_i^2-z)},
\end{equation}
as in the proof of \cref{lem:key}.
\begin{proposition}\label{prop:ceil} For every $0\le b\le1$,
\[u^*(b)\ \le\ \min\{\,0.75-0.44837\,b,\ \ 0.750911-0.454945\,b,\ \ 0.756734-0.469761\,b\,\}.\]
\end{proposition}
\begin{proof}
Let $x_1=0$ and $x_i=-M^i$ for $i\ge2$. Put the favorites in places $2$ and $J\ge3$. Let $w$ be a limit of the expected sample shares on $x$ as $B\to\infty$ and then $M\to\infty$. For $j\ge2$ let $D=M^{j+1/2}$ and choose shifts $a_{ji}\ge0$ for $i<j$. Raise arm $j$ to $D$, lower each arm $i<j$ by $a_{ji}D$, and leave the deeper arms unchanged. Arm $j$ is now best, with gaps $(1+a_{ji})D(1+o(1))$ to the arms $i<j$ and much larger gaps to the others, which drop out of \eqref{eq:Q}. Divide \eqref{eq:com} by $D^2/2$. Promise (iii) gives
\begin{equation}\label{eq:rows}
w_j+\sum_{i<j}a_{ji}^2w_i\ \ge\ c\,\mathcal Q(1+a_{j1},\dots,1+a_{j,j-1}),
\end{equation}
and if $j$ is a favorite, promise (i) replaces the right side by $\frac u4(1+\min_ia_{ji})^2$.

For $j=2$ take $a_{21}=1$, so $w_1+w_2\ge u$. For $j=J$ let all shifts equal $a$. For every other $j$ let $a_{j1}=a_{j2}$. Define $\lambda_j=1-\sum_{k>j}\lambda_ka_{kj}^2$ for $j=K,\dots,3$ and $\lambda_2=1-\sum_{k\ge3}\lambda_ka_{k1}^2$, and suppose that all of them are nonnegative. Multiply the inequality for each $j$ by $\lambda_j$ and add. Every $w_i$ then has coefficient one, and $\sum_iw_i\le1$, so
\begin{equation}\label{eq:line}
1\ \ge\ u\Big(\lambda_2+\frac{\lambda_J}4(1+a)^2\Big)+\frac b{U_K}\sum_{j\ge3,\,j\ne J}\lambda_j\,\mathcal Q(1+a_{j\cdot}).
\end{equation}
For fixed shifts, this is a line in the $(b,u)$ plane that holds for every $b$. The three lines use $J=8$, $10$ and $17$. For $J=8$ we take $a=\frac13$, and zero shifts for arms $1$, $2$ and $8$ in all other rows, which gives the coefficient of $u$ exactly $\frac43$. The script \texttt{certify\_ceiling.py} proposes shifts numerically, rounds them to rational numbers, bounds $U_K$ from above and each $\mathcal Q$ from below by evaluating \eqref{eq:Q} at a rational $z$, and verifies the three lines in exact arithmetic.
\end{proof}
Two changes to the proof of \cref{thm:nec} lower the bound. The second name sits deeper, so the algorithm has to pay for the outsiders above it first. The arms already in place move by different amounts, which makes it cheaper to deceive the algorithm about the arms that it has sampled little.

\subsection{Challenger with reuse}
Let $H=\frac{uB}4$. \emph{All sample counts in this section are in units of $H$}, and rounding to whole samples changes them by $O(1/H)$, which we drop. Let $h=\frac43$, the count at which the contest of \cref{sec:short} starts with three finalists. Let $\gamma=4c/u$.

\begin{lemma}[Losing to rivals with different counts]\label{lem:wit} Suppose that the best arm has count $n$ and that $q$ rivals have counts $y_1,\dots,y_q$. Let $\theta_i>0$ with $\sum_i\theta_i^2=1$, and let $\ell_i=\sqrt{\theta_i^3(1+\theta_i)}$. If
\begin{equation}\label{eq:wit}
\frac{(\sum_i\ell_i)^2}n+\sum_i\frac{\ell_i^2}{y_i}\ \le\ \frac{(1+\sum_i\theta_i)^3}\gamma,
\end{equation}
then the event that all $q$ rivals are at least level with the best arm has exponent at least $c\,\es(\mu)$.
\end{lemma}
\begin{proof}
Let $\Delta_i$ be the gaps. We first show that $\sum_i\ell_i\Delta_i\ge(1+\sum_i\theta_i)^{3/2}\sqrt{2\es}$. Let $w$ be the oracle allocation, with $w_0$ the share of the best arm. Then $\Delta_i\ge\sqrt{2\es}\,(1/w_0+1/w_i)^{1/2}$ for each $i$, so it is enough to bound $F(w)=\sum_i\ell_i(1/w_0+1/w_i)^{1/2}$ from below over all allocations. The function $F$ is convex, because each summand is the Euclidean norm of the positive convex functions $w_0^{-1/2}$ and $w_i^{-1/2}$. At $w_0=(1+\sum_i\theta_i)^{-1}$ and $w_i=\theta_iw_0$ all its partial derivatives equal $-\frac12w_0^{-3/2}$, because $\sum_i\theta_i^2=1$. So this is the minimum over allocations, and its value is $\sum_i\theta_i(1+\theta_i)w_0^{-1/2}=(1+\sum_i\theta_i)^{3/2}$.

On the event, $\sum_i\ell_i(\bar X_i-\bar X_0)\ge0$. This variable has mean $-\sum_i\ell_i\Delta_i$ and variance $\frac1H$ times the left side of \eqref{eq:wit}. So the event has probability at most $\exp\{-\frac H2\cdot2\gamma\es\}=\exp\{-c\,\es B\}$.
\end{proof}

\begin{algorithm}[t]
\caption{\CC\ with reuse ($64$ arms, two names; counts in units of $H=uB/4$)}\label{alg:reuse}
\begin{algorithmic}[1]
\State \textbf{Measure the favorites.} Bring both favorites to count $t$. Let $A$ and $F$ be the favorites with the lower and the higher mean, and let $X_A\le X_F$ be these two means. They stay fixed during Stage 1. Set the debits $D_0=P_0=E=0$.
\State \textbf{Stage 1: find a challenger.}
\For{$q=62,\dots,2$ outsiders left}
\State Bring every outsider that is left to count $x_q$. Sample each of them once more, repeatedly, until their common count $n$ and their lowest mean $L$ satisfy $L\le X_A$, or $n\ge y_q$ and $L\le X_F$, or $n\ge z_q$.
\If{$q=2$ and $n<2x$}
\State Let $i$ be the outsider with the lower mean and $k$ the other. Keep $i$ at count $n$ and bring $k$ to count $2x$.
\State Sample $k$ until its mean is below that of $i$, or until its count is $\frac83x$.
\If{the mean of $k$ is below that of $i$, at count $p$}
\State Drop $k$. Set $E=p-x$, and let $Z$ be the mean of $k$ just before it fell below $i$.
\State \textbf{go to} Stage 2.
\EndIf
\EndIf
\State Drop the outsider with the lowest mean. Add $n-x_q$ to $D_0$ if $n\le y_q$, and to $P_0$ if $n>y_q$.
\EndFor
\State \textbf{Stage 2: the contest.} Let $P=\min\{P_0,\frac34\}$, $D=D_0+P_0-P$, and let $O$ be the last outsider. Bring $A$, $F$ and $O$ to counts $h-D$, $h$ and $h-P-E$.
\State For the outsider, count $E$ further samples with mean $Z$: at \emph{nominal} count $m$, its score is $\frac1m\big[(m-E)\bar X_O(m-E)+EZ\big]$. The favorites use their means.
\State For $\frac23H$ rounds, rank $A$, $F$ and $O$ and sample each of the two leaders once.
\State \Return the finalist with the highest score.
\end{algorithmic}
\end{algorithm}

\paragraph{Thresholds.} Suppose that $q\ge2$ outsiders are left. For $p\in\{0,1,2\}$ let $n_{q,p}$ be a count $n$ that satisfies \eqref{eq:wit} for the following rivals: $p$ favorites with count $t$, all with the same $\theta$, and $q-1$ outsiders with count $\rho_pn$, all with the same $\theta$. Here $\rho_p=1$, except that $\rho_1=\frac{12}5$ and $\rho_2=\frac83$ at $q=2$. Let $z_q\ge n_{q,0}$ and $y_q\ge n_{q,1}$, and let $x_q\ge\max\{n_{q,2},\,\frac9{10}y_q,\,\frac13z_q\}$ with $x_q<y_q\le z_q$. So an outsider can be dropped at count $z_q$ on the evidence of the other outsiders alone, at count $y_q$ if one favorite is also ahead of it, and at count $x_q$ if both favorites are. All three thresholds are nondecreasing as $q$ falls. We write $x=x_2$, $y=y_2$ and $z=z_2$. There are two certified schedules.
\begin{center}\small\begin{tabular}{@{}lcccccccc@{}}\toprule
 & $b$ & $u$ & $\bar d$ & $t=h-\bar d$ & $x_2$ & $y_2$ & $z_2$ & Share of budget used\\\midrule
Strong & $\frac12$ & $0.5125$ & $0.142$ & $1.1913$ & $0.20897$ & $0.22593$ & $0.57637$ & $0.999986$\\
Light & $\frac14$ & $0.6331$ & $0.067$ & $1.2663$ & $0.07937$ & $0.08785$ & $0.23329$ & $0.999992$\\\bottomrule\end{tabular}\end{center}
Let $T=\sum_q(z_q-x_q)$, $\underline m=h-T+z-x$ and $[a]_+=\max\{a,0\}$, with sums over $q=2,\dots,62$. Let
\begin{equation}\label{eq:Phi}
\Phi(d)=\frac d{\varphi(d)},\qquad \varphi(d)=\frac{1-3d}9-\frac dt+\frac d{h-d}\qquad(0\le d\le\bar d).
\end{equation}
Both schedules satisfy the following conditions.
\begin{align}
&\textstyle\sum_q(y_q-x_q)\le\bar d,\qquad T\le\frac34+\min\{0.077,\bar d\},\qquad\frac u4\big(\frac{16}3+\sum_qx_q\big)\le1,\label{eq:c1}\\
&\textstyle\frac{12}5y\le\frac83x\le z\le h-\frac34,\qquad \underline m\ge\frac{11}3x,\label{eq:c2}\\
&\textstyle\frac1{h-3/4}+\frac1t\le\frac4\gamma,\qquad\frac1t+\frac{\underline m+40x/9}{\underline m^2}\le\frac4\gamma,\label{eq:c3}\\
&\textstyle z+\sum_q[17(z_q-x_q)-z_q]_+\le\big(17-\frac32\big)\frac34,\label{eq:c4}\\
&\textstyle\sum_{q\in\mathcal S}y_q\ge\Phi\big(\sum_{q\in\mathcal S}(y_q-x_q)\big)\label{eq:c5}
\end{align}
whenever $\mathcal S$ consists of the first stages in increasing order of $y_q/(y_q-x_q)$. The script \texttt{certify\_rule.py} computes the thresholds with one-sided rounding and verifies these conditions at every stage in exact rational arithmetic.

\paragraph{The idea.} \CC\ screens the outsiders without looking at the favorites. \Cref{alg:reuse} measures the favorites first. An outsider that falls below them can leave early, because their samples also testify against it. An outsider that stays above a favorite earns more samples. These samples are evidence against that favorite, so it can start the contest with correspondingly fewer. The debits keep the account.

In line 9, $Z$ is the mean of $k$ at count $n$ if $k$ is already below $i$ at count $2x$, and its mean one sample earlier otherwise. Let $e$ be the count at which $Z$ was taken. Then $Z$ is at least the mean of $i$ at count $n$. Also $E\le e$, because $E=x\le n$ in the first case and $E=p-x$ with $e=p$ up to one sample in the second. Finally $E\le\frac53x$.

\paragraph{Budget.} An outsider dropped with $q$ left has count $x_q$ plus its debit, or $x+E$ at an exchange in line 9. So the $61$ dropped outsiders use $\sum_qx_q+D+P+E$. The finalists start the contest with $3h-D-P-E$, and the contest uses $2\cdot\frac23$. The debits cancel, and the total is $\sum_qx_q+\frac{16}3$, which fits by \eqref{eq:c1}. The starting counts are never below the counts already taken. First, $D\le\bar d$: if $P_0\le\frac34$ then $D=D_0\le\sum_q(y_q-x_q)$, and otherwise $D=D_0+P_0-\frac34\le T-\frac34$. So $h-D\ge t$. If $E=0$, the outsider has at most $z\le h-\frac34$ samples. If $E>0$, all debits come from stages $q\ge3$, so $h-P\ge\underline m\ge\frac{11}3x$, and $h-P-E\ge2x>n$.

\begin{proposition}\label{prop:reuse} For both schedules, \cref{alg:reuse} keeps the promises $(2,u,0,b)$.
\end{proposition}
We treat the two cases separately. Each kind of error is a statement about means of prefixes with given lengths. For fixed $K$ there are polynomially many choices of arms and lengths, so a union bound lets us fix them, and no conditioning on the adaptive decisions is needed.

\subsection{When an outsider is best}
Here we need the exponent $c\,\es$ for every way to lose.

\emph{Stages $q\ge3$, and $q=2$ with $n\ge z$.} When the best arm is dropped, the other $q-1$ outsiders are at least level with it at the same count. If the stage ended with $L\le X_A$, so are both favorites, and $n\ge x_q\ge n_{q,2}$. If it ended with $L\le X_F$ and $n\ge y_q$, so is one favorite, and $n\ge n_{q,1}$. Otherwise $n\ge z_q\ge n_{q,0}$. \Cref{lem:wit} applies in each case, since more samples only relax \eqref{eq:wit}.

\emph{Stage $q=2$ with $n<z$.} At least one favorite was at least level with the lower outsider when the stage ended. Let $p$ be the number of such favorites that the stopping condition provides, and let $\tau=x$ if $p=2$ and $\tau=y$ if $p=1$. Then $\tau\le n$ and $\tau\le\frac{10}9x$. Suppose that the best arm is $i$, and that $k$ is still ahead at count $\frac83x$. Then $i$ has count at least $\tau$ and its outsider rival has count $\frac83x\ge\rho_p\tau$ by \eqref{eq:c2}, so \eqref{eq:wit} holds. In the remaining cases the best arm is $k$, dropped in line 9, or it is dropped at $n\ge2x$. Then its count is at least $2x$, the count of its outsider rival is at least $x$, and the same favorites are at least level with it, because in line 9 its mean is below that of $i$. Compare with \eqref{eq:wit} at $n=\tau$. In the schedules the common $\theta$ of the favorites is at least that of the outsider when $q=2$, so the outsider carries at most half of $\sum_i\ell_i$. The two terms that change are therefore at most $\frac\tau{2x}+\frac\tau{4x}\le\frac56$ of the first term $(\sum_i\ell_i)^2/\tau$, and \eqref{eq:wit} still holds.

\emph{The contest.} A favorite with count at least $t$ finishes at least level with the best arm. If $E=0$, the best arm has count at least $h-\frac34$. The difference of the two means has mean at most $-\Delta_{(1)}$ and variance at most $\frac1H\cdot\frac4\gamma$ by \eqref{eq:c3}. The exponent is at least $\frac{H\Delta_{(1)}^2\gamma}{8B}=c\,C(\mu)\ge c\,\es(\mu)$. If $E>0$, the score of the best arm at nominal count $m$ is at least $\frac1m\big[(m-E)\bar X_O(m-E)+E\bar X_O(n)\big]$, because $Z\ge\bar X_O(n)$. This has mean $\mu_O$, and since $n\le m-E$ its variance is
\[\frac1H\cdot\frac{m+E+E^2/n}{m^2}\ \le\ \frac1H\cdot\frac{m+40x/9}{m^2},\]
using $E\le\frac53x$ and $n\ge x$. Since $m\ge\underline m$, \eqref{eq:c3} gives the same exponent.

\subsection{When a favorite is best}
Let the favorite $i$ be best and let $\Delta=\Delta_{(1)}$. Every other arm has mean at most $\mu_i-\Delta$. The favorites are never dropped, so an error means that another finalist $j$ finishes at least level with $i$. For each way in which this can happen we give a linear combination of means that is nonnegative on the event, has mean at most $-\Delta$, and has variance at most $\frac1H(1+o(1))$. Then the error has exponent at least $\frac{H\Delta^2}{2B}=u\,C(\mu)$. This is promise (i), and since $u\ge c$ and $C\ge\es$ also promise (iii). From here on, variances are in units of $\frac1H$. The means of one arm at counts $v\le w$ then have covariance $\frac1w$.

\paragraph{Evidence from Stage 1.} The function $\Phi$ in \eqref{eq:Phi} gives the evidence that makes up for a debit $d$. We have $\varphi(0)=\frac19$ and $\varphi(\bar d)=\frac{1-3\bar d}9>\frac1{16}$, and $\varphi$ is decreasing, because $\varphi'(d)=-\frac13-\frac1t+\frac h{(h-d)^2}\le-\frac13-\frac1t+\frac h{t^2}<0$ for $t\ge1.19$. So $9d\le\Phi(d)\le16d$. Next,
\[\Phi'(d)=\frac1{\varphi(d)^2}\Big[\frac19-\frac{d^2}{(h-d)^2}\Big],\qquad \varphi^3\Phi''=2\Big(\frac13+\frac1t-\frac{h^2}{(h-d)^3}\Big)\varphi+2d(\varphi')^2>0,\]
since $t^2(1+\frac t3)>h^2$. So $\Phi$ is convex, and $\Phi'\le17$ for $d\le\min\{0.077,\bar d\}$.

\begin{lemma}\label{lem:groups} There are two disjoint groups of dropped outsiders with the following property. The arms of the first group have prefixes with means above $X_A$ and total length at least $\Phi(D)$. The arms of the second group have prefixes with means above $X_F$, and hence above $X_A$, and total length at least $\frac32P$. The outsider dropped in line 9 is in neither group.
\end{lemma}
\begin{proof}
Consider an arm dropped with $q$ outsiders left, count $n$ and debit $\delta=n-x_q>0$. Its last sample came from a round of line 4, perhaps with more outsiders left, but then with thresholds that are no larger. Just before that round, the stopping conditions failed. So its prefix, shorter by one sample, had mean above $X_A$. If the debit went to $P_0$, then $n>y_q$ and its mean was also above $X_F$.

\emph{Debits to $D_0$.} Here $\delta\le y_q-x_q$, so $n=x_q+\delta\ge\delta\,\frac{y_q}{y_q-x_q}$. For a given total $D_0$, the smallest total length is reached by filling the stages in increasing order of $\frac{y_q}{y_q-x_q}$. This minimum is a piecewise linear function of $D_0$, and by \eqref{eq:c5} it is at least $\Phi$ at each of its breakpoints. Since $\Phi$ is convex, it is at least $\Phi$ in between. So the total length is at least $\Phi(D_0)$.

\emph{Debits to $P_0$.} Since $x_q\ge\frac13z_q$ and $n\le z_q$, we have $n\ge\frac32\delta$, and the total length is at least $\frac32P_0$. If $P_0\le\frac34$, then $D=D_0$ and $P=P_0$, and we are done. If $P_0>\frac34$, the total length is also at least
\[17P_0-\sum_q[17(z_q-x_q)-z_q]_+\ \ge\ 17\big(P_0-\tfrac34\big)+z+\tfrac32\cdot\tfrac34\]
by \eqref{eq:c4}. Now $D=D_0+P_0-\frac34\le T-\frac34\le0.077$. Move whole arms from this group to the first until at least $17(P_0-\frac34)$ has moved. The excess is at most one arm, and hence at most $z$, so $\frac32\cdot\frac34=\frac32P$ stays. The first group has at least $\Phi(D_0)+17(P_0-\frac34)\ge\Phi(D)$, because $\Phi'\le17$.
\end{proof}

\paragraph{Two ways to combine comparisons.} (a) \emph{A rival that was itself behind.} Suppose that rival $j$ with count $m$ is at least level with $i$, and that at an earlier count $r\le m$ it was at most level with other rivals of total count $S$. Let $\bar W$ be the average of their means, weighted by count, so $\bar W\ge\bar X_j(r)$. Add $\tau(\bar W-\bar X_j(r))$ to the mean of $j$, with $\tau=[m(\frac1S+\frac1r)]^{-1}\le\frac rm$. This does not lower the observed value, its mean is at most $\mu_i-\Delta$, and its variance is that of a rival with the \emph{effective count}
\begin{equation}\label{eq:eff}
m+\frac S{1+S(\frac1r-\frac1m)} .
\end{equation}
In particular, if $F$ is best and the rival $A$ starts the contest with $D$ fewer samples, the first group of \cref{lem:groups}, with $r=t$, restores its full nominal count: $S\ge9D$ adds at least $\frac{9D}{1+9D/t}\ge D$.

(b) \emph{Two comparisons with the best arm.} Suppose that a rival with count $m$ is at least level with $i$ when $i$ has count $v$, and that independent rivals of total count $S$ were at least level with $i$ when it had count $r\le v$. The two differences have variances $\frac1m+\frac1v$ and $\frac1S+\frac1r$ and covariance $\frac1v$. Their best convex combination has variance
\begin{equation}\label{eq:two}
\frac1v+\Big(m+\frac S{1+S(\frac1r-\frac1v)}\Big)^{-1}.
\end{equation}
Replacing a count of $i$ by a smaller one can only increase the variance of a convex combination of such differences.

\emph{The exchange in line 9.} If $E>0$, the score of the outsider contains $E$ copies of $Z$, a mean of $e\ge E$ samples of the dropped arm $k$. In every combination below, the scores of the outsider enter with total weight nonnegative on its own samples and on $Z$, because $\tau\le\frac rm$ and $E\le r$. So the mean is still at most $\mu_i-\Delta$. The variance is at most that of $E$ independent samples, because $E^2/e\le E$. We can therefore compute with nominal counts. Arm $k$ is in neither group of \cref{lem:groups}.

Let $d=D$ if $i=A$ and $d=0$ if $i=F$. Rivals that were at least level with $i$ at count $t$ have total count at least $S=\Phi(d)+\frac32P$: both groups if $i=A$, and the second group if $i=F$. If $i=F$, the first group restores the count of $A$ as described in (a). Let $l=h-d$ be the count of $i$ at the start of the contest. In nominal and restored counts, the contest starts with $h$ for the other favorite and $h-P$ for the outsider.

\paragraph{Case 1: the best favorite is sampled in every round.} Its final count is $2-d$. We show that the rival $j$ has effective count at least $2-P$. If $j$ is also sampled in every round, this is its nominal count. Otherwise, consider the last round that skips $j$, when $j$ has count $r$ and the third finalist, with count $f$, is at least level with it. By \eqref{eq:eff} the effective count is at least
\[m+\Big(\frac1f+\frac1r-\frac1m\Big)^{-1}\ \ge\ \frac4{\frac1f+\frac1r}\ \ge\ \frac4{\frac1t+\frac1{h-P}}\ \ge\ 2-P.\]
The first step is $\frac{s^2}{s-1}\ge4$ with $s=m(\frac1f+\frac1r)$. The last step is $\frac{2-P}t+\frac{2-P}{h-P}\le\frac2{1.19}+1+\frac87<4$. Neither group of \cref{lem:groups} is used here.

Now apply \eqref{eq:two} with $v=2-d$, $r=t$ and $S$. The variance is at most $1$ if $\frac S{1+S\omega}\ge P+\frac d{1-d}$, where $\omega=\frac1t-\frac1{2-d}\le\frac1{1.19}-\frac12$. Let $s_0=P+\frac d{1-d}$. Then $s_0\le0.916$, so $s_0\omega<\frac13$, and $S\ge9d+\frac32P\ge\frac32s_0$. Hence $\frac S{1+S\omega}\ge\frac{3s_0/2}{1+3s_0\omega/2}\ge s_0$.

\paragraph{Case 2: some round skips the best favorite.} Let $a-h$ be the length of the rounds that sample $i$, so $h\le a\le2$ and the final count of $i$ is $v=a-d$. The returned rival $j$ is at least level with $i$ at the end. The third finalist $k$ is at least level with $i$ just before the last round that skips $i$. Let $m_j$ and $m_k$ be the counts of $j$ and $k$ in these two comparisons. Both rivals are sampled in every round that skips $i$. At the end, the counts of the three finalists add up to $l+h+(h-P)+2(2-h)$, so those of the two rivals add up to $4-P-(a-h)$. After its comparison, $k$ is sampled only in rounds that also sample $i$. Hence
\[m_j\ge h-P,\qquad m_j+m_k\ge4-P-2(a-h).\]
The count of $i$ in the comparison with $k$ is at least $l$, and we may replace it by $l$. First combine, by \eqref{eq:two} at count $l$, the comparison with $k$ and the evidence $S$ at count $t$. The result has the effective count $m_k+S_0$ with $S_0=S/\big(1+S(\frac1t-\frac1l)\big)$. Then combine with the final comparison. The variance is at most
\[\frac1v+\Big(m_j+\frac{m_k+S_0}{1+(m_k+S_0)(\frac1l-\frac1v)}\Big)^{-1}.\]
The bracket does not decrease when count is moved from $k$ to $j$. So the variance is at most
\[V(a)=\frac1v+\Big(\mathsf x+\frac{\mathsf Y}{1+\mathsf Y(\frac1l-\frac1v)}\Big)^{-1},\qquad \mathsf x=h-P,\qquad \mathsf Y=4+h-2a+S_0 .\]

\emph{A bound on $S_0$.} We claim that
\begin{equation}\label{eq:S0}
S_0\ \ge\ \frac{9d}{1-3d}+\frac65P .
\end{equation}
Let $\zeta=\frac1t-\frac1l=\frac{\bar d-d}{lt}$. By definition $\frac1{\Phi(d)}+\zeta=\frac{\varphi(d)}d+\frac1t-\frac1{h-d}=\frac{1-3d}{9d}$, so the evidence $\Phi(d)$ alone gives the first term exactly. The evidence $\frac32P$ adds $\frac32P\big/\big[(1+\Phi(d)\zeta)(1+S\zeta)\big]$. Here $\Phi(d)\zeta\le\frac{16d(\bar d-d)}{t^2}<0.06$ and $S\zeta\le\frac{(16d+9/8)(\bar d-d)}{t^2}<0.13$, so the product is below $\frac54$.

\emph{Only the ends of the range matter.} Let $r=v/\mathsf Y$, which increases with $a$, and note that $\Lambda=\mathsf Y+2v$ does not depend on $a$. Differentiating, $V'(a)$ has the sign of
\[\sqrt{1+2r^2}-1-\mathsf x\Big(\frac1l+\frac{2r-1-1/r}\Lambda\Big),\]
which is convex in $r$. At $a=h$ we have $v=l$, and it is at most $(l/\mathsf Y)^2-\mathsf x/\mathsf Y$. This is negative, because $\mathsf x\mathsf Y\ge(h-P)(\frac83+\frac65P)\ge\frac{749}{360}>\frac{16}9\ge l^2$. A convex function that starts negative changes sign at most once, from negative to positive. So $V(a)\le\max\{V(h),V(2)\}$.

\emph{At $a=h$.} Here $V=\frac1l+\frac1{4-P+S_0}$, and $V\le1$ means $4-P+S_0\ge\frac l{l-1}=4+\frac{9d}{1-3d}$. This is \eqref{eq:S0}.

\emph{At $a=2$.} Here $v=2-d$ and $\mathsf Y=h+S_0\ge h+9d+\frac65P$. With this lower bound in place of $\mathsf Y$, the bracket in $V$ decreases in $P$, because $\frac1l-\frac1v\ge\frac14$ and $\frac65<(1+\frac h4)^2$. So let $P=\frac34$ and $\mathsf Y=h+9d+\frac9{10}$. Then $V\le1$ is equivalent to
\[12(1-d)\mathsf Y\ \ge\ (17-5d)\Big(1+\mathsf Y\Big(\frac1l-\frac1v\Big)\Big).\]
After multiplication by $45\,l\,v$, the difference of the two sides is $37+d(4619-24099d)+d^3(20079-4860d)$, which is positive for $0\le d\le0.142$.

This proves \cref{prop:reuse}. The guarantee for the favorites is tight. With no debits, a favorite that is skipped in every round of the contest gives $V=\frac34+\frac14=1$.\hfill$\square$

\subsection{Every protection level up to one half}
\begin{proof}[Proof of \cref{thm:sixty}]
The upper bounds on $u^*$ are \cref{prop:ceil}. For the lower bounds, let $(b_0,u_0)$ be the pair of one of the two schedules. For $0<b\le b_0$ let
\[u=\frac34-\Big(\frac34-u_0\Big)\frac b{b_0},\qquad\varrho=\frac{b\,u_0}{b_0\,u}\le1,\]
and run \cref{alg:reuse} with $u$ in the definition of $H$, with all thresholds $x_q,y_q,z_q$ multiplied by $\varrho$, and with $t$, $\bar d$ and $h$ unchanged. The constant $\gamma=4b/(uU_K)$ is also multiplied by $\varrho$. So both the right side of \eqref{eq:wit} and the terms of the outsiders are divided by $\varrho$, while the terms of the favorites do not change, and the thresholds remain valid. Conditions \eqref{eq:c1}--\eqref{eq:c4} are preserved: the sums over stages shrink, $\underline m$ grows and $\frac4\gamma$ grows. In \eqref{eq:c5} the left side and the argument of $\Phi$ shrink by the factor $\varrho$, and $\Phi(\varrho d)\le\varrho\,\Phi(d)$ by convexity and $\Phi(0)=0$. For the budget, $u\varrho=u_0b/b_0$ gives
\[\frac{4u}3+\frac{u\varrho}4\sum_qx_q\ \le\ \frac{4u}3+\frac b{b_0}\Big(1-\frac{4u_0}3\Big)=1 .\]
The strong schedule gives $u=\frac34-0.475\,b$ for $b\le\frac12$, and the light one gives $u=\frac34-0.4676\,b$ for $b\le\frac14$. The upper bound of \cref{prop:ceil} minus these lines is largest at $b=\frac12$, where it is below $0.0094$, and at $b=\frac14$, where it is below $0.0041$.
\end{proof}

\paragraph{Numerical checks.} We searched for reward sequences that make \cref{alg:reuse} fail as cheaply as possible, at 64 arms and for both schedules. When a favorite is best, the cheapest failures cost exactly what the theorem promises. When an outsider is best, they cost at least as much, up to rounding of the thresholds to whole samples. If the debits are changed so that they no longer match the evidence, the search finds failures that are up to $6\%$ cheaper than the promise.

\section{The price of trust against the static oracle}\label{app:price}
The usual formulation of consistency and robustness asks for a $1-\eps$ fraction of the oracle's exponent under exact advice, and then for the smallest worst-case loss. Suppose the algorithm sees a full vector of predicted means $\hmu$. Let $c^*_K(\eps)$ be the smallest $c$ such that some consistent algorithm has $e(\mu;\mu)\ge(1-\eps)\es(\mu)$ and $e(\mu;\hmu)\ge\es(\mu)/c$ for all $\mu,\hmu$. Let $L_K=\sum_{s=2}^{K-1}\frac1{\kappa_s}=\ln K+O(1)$.
\begin{corollary}[Price of trust]\label{cor:price} For all $K\ge3$ and $0<\eps<1$,
\[\frac{L_K}\eps\ \le\ c_K^*(\eps)\ \le\ \max\Big\{\frac{U_K-\frac12}\eps,\ \frac1{1-\eps}\Big\}.\]
Hence $c^*_K(\eps)\sim\frac{\ln K}\eps$ as $K\to\infty$, for each fixed $\eps$.
\end{corollary}
The lower bound allows the algorithm to see every predicted mean. The upper bound is attained by \CC, which uses only the predicted winner. So more detailed predictions cannot improve the leading term. Without advice the loss is $\sim\ln K$ \citep{dewasurendra2026universal}, and exploiting good advice multiplies it by $1/\eps$.
\begin{proof}
\emph{Lower bound.} Use the instances of \cref{app:nec} with exact advice $\hmu=z$. The requirement at $z$ and $\es(z)\to\frac12$ give $w_1+w_2\ge1-\eps-o(1)$, so $\sum_{j\ge3}w_j\le\eps+o(1)$. With $\alpha=0$, the requirement at $y$ for arm $j$ gives $w_j\ge\frac{1-o(1)}{c\,\kappa_{j-1}}$. Sum over $j$.
\emph{Upper bound.} Run \CC\ with $m=1$, $u=1-\eps$, $g=0$ and $c=b/U_K=\min\{\frac\eps{U_K-1/2},1-\eps\}$. With $q=N-t$ at every step, $J\le c\sum_{q=1}^{K-2}a_q\le c(U_K-\frac12)\le\eps$, so \eqref{eq:suff} holds. If the top pick is right, the exponent is at least $(1-\eps)C\ge(1-\eps)\es$. It is always at least $c\,\es$.
\end{proof}

\section{Further numerical results on the theory}\label{app:finite}
\begin{figure}[ht]\centering\includegraphics[width=.6\textwidth]{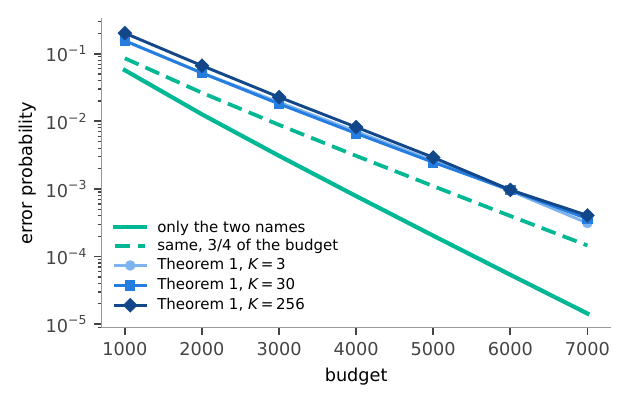}
\caption{\Cref{thm:short} in simulation. The winner is one of two named arms, and every rival is $0.1$ below it. Each point uses 400{,}000 runs. The error of the algorithm falls at the same rate as a test of the two names alone with three quarters of the budget, for every $K$.}\label{fig:sim}\end{figure}

\Cref{fig:sim} tests the rate in \cref{thm:short} with small errors. From a budget of 3{,}000 to 7{,}000, the error of the two names alone with three quarters of the budget falls by a factor of $61$. The error of the algorithm falls by factors of $61$, $50$ and $56$ for $K=3$, $30$ and $256$. It is about $2.1$ to $2.8$ times larger at the largest budget, because two rivals can win instead of one and the pilot uses part of the budget. Constant factors of this kind do not affect the exponent.

\begin{figure}[ht]\centering\includegraphics[width=.62\textwidth]{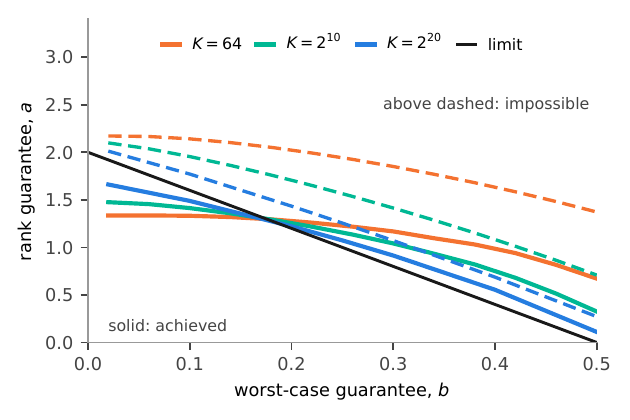}
\caption{Finite numbers of arms when every rank is covered. One name is promised $u=\frac12$, and rank $r$ is promised $g_r=a/(r\ln K)$. Points below a solid line are achieved by \CC. Points above the dashed line of the same color are impossible. Both approach the black line $\frac12+\frac a4+b=1$ slowly.}\label{fig:finite}\end{figure}

\Cref{fig:finite} shows how far the finite-$K$ bounds are from the limit when every rank is covered. At $b=\frac14$, the largest achieved $a$ is $1.23$ at $K=64$ and $1.07$ at $K=2^{20}$. The largest $a$ that is not ruled out is $1.94$ and $1.26$. The limit is $1$.

\section{Experimental details and further results}\label{app:exp}
\subsection{Evaluations needed: details}
A test of two correct names splits its budget equally. Its error is $5\%$ at a budget of $(2z/\Delta)^2$, where $z=1.645$ and $\Delta=0.1$ is the gap. For every rule and condition, we simulate the error on a grid of budgets with ratio $\sqrt2$, with at least 10{,}000 runs per budget for the elimination rules and 1{,}000 to 4{,}000 for top-two sampling, and interpolate the logarithm of the error in the logarithm of the budget. The distant rivals are 3 below the close ones. With one close rival, the wrong names are this rival and a distant arm.

Sequential Halving keeps all samples of the arms that remain. The advice-free search drops one arm at a time and is run on the whole budget. Top-two sampling draws the leader by Thompson sampling and, with probability $\frac12$, samples instead the challenger with the smallest transportation cost, which is the rule T3C of \citet{shang2020fixed}. It starts with one sample per arm. A prior acts as pseudo-samples. In \cref{tab:cost}, every arm starts with $10/\Delta^2$ of them, at the value $\Delta$ above the level of the unlisted arms for the two names and at that level for the others. With weights of 3, 30 and 100 times $1/\Delta^2$ and the correct level, the costs are $2.3$, $1.1$ and $1.1$ with right names and $49$, $94$ and $206$ with wrong ones. For the estimated level, a fifth of the budget is first spread evenly over all arms, and the average of the unlisted arms replaces their level.
If the prior covers only the two names and says nothing about the unlisted arms, its gain is small: the cost is $24$ with right names and $52$ with wrong ones. \Cref{tab:crowd} gives all costs by the number of close rivals, and \cref{tab:prior} compares fields in which the rivals are spread out.

\begin{table}[t]\centering\footnotesize\setlength{\tabcolsep}{5pt}
\caption{Evaluations needed for an error of 5\%, by the number of close rivals, as a multiple of the test of two correct names.}\label{tab:crowd}
\begin{tabular}{@{}llcccccc@{}}\toprule
Rule & Names & 1 & 3 & 7 & 15 & 31 & 63\\\midrule
\CC, strong & right & 2.3 & 3.4 & 4.0 & 4.3 & 4.4 & 4.6 \\
 & wrong & 2.4 & 7.0 & 17 & 33 & 59 & 107 \\
\CC, light & right & 1.6 & 2.5 & 2.7 & 2.9 & 2.9 & 2.9 \\
 & wrong & 1.7 & 14 & 35 & 66 & 114 & 210 \\
Advice-free search & right & 3.4 & 6.4 & 11 & 18 & 31 & 55 \\
 & wrong & 3.4 & 6.3 & 11 & 18 & 31 & 54 \\
Sequential Halving & right & 3.0 & 5.7 & 9.6 & 18 & 38 & 102 \\
 & wrong & 3.1 & 5.7 & 9.6 & 18 & 38 & 102 \\
Top-two sampling & right & 1.1 & 3.7 & 6.7 & 13 & 23 & 42 \\
 & wrong & 1.1 & 3.6 & 6.7 & 13 & 23 & 45 \\\bottomrule
\end{tabular}\end{table}

\begin{table}[t]\centering\footnotesize\setlength{\tabcolsep}{5pt}
\caption{Three fields of 63 rivals: all at the gap $0.1$ from the winner, or spread evenly from the gap $0.1$ down to 2 or 6 gaps further below. Costs as in \cref{tab:cost}.}\label{tab:prior}
\begin{tabular}{@{}lcccccc@{}}\toprule
 & \multicolumn{2}{c}{All rivals equal} & \multicolumn{2}{c}{Spread over 2 gaps} & \multicolumn{2}{c}{Spread over 6 gaps}\\
Rule & right & wrong & right & wrong & right & wrong\\\midrule
\CC, strong & 4.6 & 107 & 3.0 & 33 & 2.7 & 13 \\
\CC, light & 2.9 & 210 & 2.0 & 64 & 1.9 & 26 \\
Sequential Halving & 102 & 102 & 28 & 28 & 9.8 & 9.8 \\
Top-two sampling & 42 & 45 & 19 & 18 & 8.5 & 8.8 \\
Top-two, prior with the true level & 1.2 & 62 & 1.2 & 33 & 1.2 & 21 \\
Top-two, prior with an estimated level & 1.5 & 57 & 1.2 & 103 & 1.2 & 385 \\\bottomrule
\end{tabular}\end{table}

\subsection{Recorded comparisons: data and details}
We use the released annotations of the AlpacaEval~2 weighted GPT-4 Turbo judge. We remove an entry that gives the same answer to every question and was built to fool automatic judges \citep{zheng2025cheating}. After removing failed judgements, there are 220 models and 789 questions annotated for every model. The 79 Vicuna questions are used only for the prediction and 80 random others are set aside, and the remaining 630 define the arms' means. Each split draws the set of questions, a pool of 160 models, and 100 campaigns of 64 models from this pool. Rewards lie in $[0,1]$. All models answer the questions in one common random order without repeats, or, in one comparison, each draws its questions at random with replacement. A model that has answered all 630 questions is known exactly, and its remaining samples add nothing.

\Cref{sec:real} uses 40 splits at the budget of 2{,}048, and the other columns of \cref{tab:trade} use 20. There are 50 simulated runs per campaign for \CC\ and Sequential Halving and 12 for top-two sampling, and ties are broken at random. Top-two sampling starts with four answers per model. The prior mean of the other models is their average on these answers. The two names start higher by $0.1$, $0.3$, $0.5$ or $1$, or, with empirical Bayes, at their own average. The prior weight is 2 to 40 answers, or an empirical Bayes estimate, also multiplied by 10. The posterior accounts for the finite number of questions. We ran 30 such priors, and \cref{tab:trade} shows those with offset $0.5$ and empirical Bayes.

Top-two sampling has the better trade between named and unnamed winners at most settings. The main exception is a budget of 2{,}048 with $b\le0.21$, where the final two models of \CC\ finish the question set. There, \CC\ loses the fewest named winners for a given share of the others found. At $b=0.25$ they no longer finish it, and the loss of named winners jumps.

\begin{table}[t]\centering\scriptsize\setlength{\tabcolsep}{4pt}
\caption{Winners lost (\%) on the recorded comparisons, by budget: winners that the older benchmark names among its two favorites, and other winners. In the last pair of columns, each model draws its questions at random with replacement.}\label{tab:trade}
\begin{tabular}{@{}lcccccccc@{}}\toprule
 & \multicolumn{2}{c}{1{,}536} & \multicolumn{2}{c}{2{,}048} & \multicolumn{2}{c}{3{,}072} & \multicolumn{2}{c}{2{,}048, random}\\
Rule & named & other & named & other & named & other & named & other\\\midrule
\CC, $b=0.05$ & 1.71 & 59.2 & 0.01 & 52.6 & 0.00 & 43.0 & 8.18 & 65.9 \\
\CC, $b=0.1$ & 2.30 & 45.2 & 0.03 & 37.2 & 0.00 & 27.0 & 9.14 & 53.5 \\
\CC, $b=0.15$ & 2.91 & 35.9 & 0.06 & 28.0 & 0.00 & 18.8 & 9.76 & 45.6 \\
\CC, $b=0.2$ & 3.60 & 30.3 & 0.11 & 22.2 & 0.00 & 14.5 & 10.51 & 40.2 \\
\CC, $b=0.25$ & 4.13 & 26.1 & 1.03 & 20.2 & 0.00 & 11.3 & 10.86 & 36.7 \\
\CC, $b=0.35$ & 5.46 & 21.1 & 2.60 & 16.0 & 0.00 & 7.6 & 12.02 & 32.1 \\
\CC, $b=0.5$ & 7.56 & 18.2 & 4.88 & 13.7 & 0.06 & 4.7 & 13.69 & 28.2 \\\addlinespace
Top-two, prior offset $0.5$, weight 2 & 5.06 & 20.1 & 1.19 & 7.9 & 0.08 & 0.7 & 11.69 & 24.3 \\
Top-two, prior offset $0.5$, weight 4 & 3.09 & 27.4 & 0.78 & 11.6 & 0.05 & 1.1 & 9.36 & 35.7 \\
Top-two, prior offset $0.5$, weight 7 & 1.69 & 41.9 & 0.48 & 18.8 & 0.07 & 2.5 & 7.41 & 58.6 \\
Top-two, prior offset $0.5$, weight 10 & 1.01 & 55.4 & 0.33 & 25.7 & 0.04 & 3.6 & 6.43 & 77.8 \\
Top-two, prior offset $0.5$, weight 15 & 0.49 & 69.4 & 0.24 & 33.7 & 0.03 & 6.6 & 6.04 & 91.8 \\
Top-two, prior offset $0.5$, weight 20 & 0.18 & 80.8 & 0.20 & 38.2 & 0.04 & 8.8 & 5.73 & 97.1 \\
Top-two, prior offset $0.5$, weight 40 & 0.02 & 96.6 & 0.09 & 50.2 & 0.00 & 13.9 & 5.74 & 99.8 \\
Top-two, empirical Bayes & 3.36 & 41.6 & 0.99 & 25.0 & 0.17 & 4.8 & 11.06 & 36.6 \\
Top-two, empirical Bayes, weight $\times10$ & 0.28 & 89.7 & 0.23 & 56.0 & 0.12 & 17.5 & 6.07 & 98.3 \\\addlinespace
Sequential Halving & 11.66 & 16.0 & 8.47 & 12.3 & 3.71 & 6.9 & 17.90 & 24.2 \\
Two names only & 0.00 & 100.0 & 0.00 & 100.0 & 0.00 & 100.0 & 5.42 & 100.0 \\\bottomrule
\end{tabular}\end{table}

\subsection{The cheapest protection on recorded comparisons}\label{sec:exact}
\begin{figure}[ht]\centering\includegraphics[width=\textwidth]{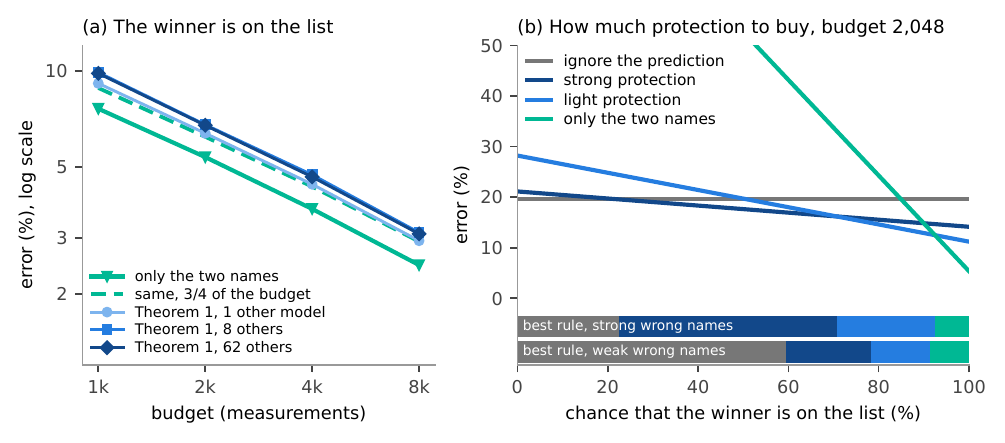}
\caption{Protection in recorded comparisons, with questions drawn at random. (a) The winner is one of the two named models. The algorithm of \cref{thm:short} performs like a test of the two names alone with three quarters of the budget, whether there are 1, 8 or 62 other models. (b) Error against the chance that the winner is on the list. The lines use wrong names that the older benchmark ranks highly. The bars at the bottom show the best rule at each point, for these wrong names and for weak ones chosen by answer length.}\label{fig:insure}\end{figure}

\Cref{thm:short} says that the cheapest protection keeps three quarters of the best exponent, however many other arms there are. \Cref{fig:insure}(a) shows this on the language-model data, with questions drawn at random. Every campaign has a shortlist with the winner and the best other model according to the older benchmark, and we run the algorithm of \cref{thm:short} with 1, 8 or 62 other models. At a budget of 2{,}048, a test of the two names alone with three quarters of the budget is wrong in $6.2\%$ of campaigns. The algorithm of \cref{thm:short} is wrong in $6.4$, $6.8$ and $6.8\%$ with 1, 8 and 62 other models. So protection costs about a quarter of the budget, and almost the same with 62 other models as with one. The pattern is the same at all four budgets. Each unlisted model gets $\max\{1,\lfloor\sqrt B/(K-m)\rfloor\}$ pilot samples, which is one sample for 62 models. This pilot finds an unlisted winner in $8\%$ of campaigns, and light protection finds $62$ to $72\%$ of them.

\subsection{How much protection to buy}\label{sec:menu}
Suppose that a rule errs with probability $E_{\mathrm{right}}$ when the list is right and $E_{\mathrm{wrong}}$ when it is wrong. Lighter protection relies more on the list, so its gap $E_{\mathrm{wrong}}-E_{\mathrm{right}}$ is larger, and it becomes the better choice as the list is right more often. To find the switching points, we run every campaign with the winner on the list and again without it. The right list has the winner and the model that the older benchmark ranks highest among the others. The wrong list has the two models that a prediction ranks highest other than the winner. At a budget of 2{,}048 and with the winner on the list, testing only the two names is wrong in $5.4\%$ of campaigns, light protection in $11.2\%$, strong protection in $14.2\%$, and the advice-free search in $19.6\%$. When the list is wrong, the order is reversed. Testing only the two names is wrong every time, light protection in $28$ to $38\%$ of campaigns and strong protection in $21$ to $27\%$, depending on whether the wrong names are strong or weak models. The gap $E_{\mathrm{wrong}}-E_{\mathrm{right}}$ grows with each lighter level in all 16 settings that we tested: four budgets, two ways of drawing questions and two kinds of wrong names.

\Cref{fig:insure}(b) shows the best of these four rules. With questions drawn at random, strong protection overtakes the advice-free search at about $23\%$ coverage when incorrect lists name strong models, and at $59\%$ when they name weak ones. Light protection takes over at $71$ and $78\%$, and the two names alone at $92$ and $91\%$. Each level of protection is the best rule over some range in all 20 splits. How a shortlist fails matters as well as how often. At $50\%$ coverage, strong protection errs in $17.6\%$ of campaigns when the wrong names are strong models, and in $20.8\%$ when they are weak.

\subsection{When to cover more than two names}\label{sec:control}
The guarantees of \cref{sec:when} favor wider protection in a crowded field. We test this with 64 Gaussian arms and set the winner's rank in the prediction. In the crowded instance, all 63 rivals are $0.3$ below the winner, so $\rho=20$. In the other, one rival is $0.08$ below and the rest are $1.5$ below, so $\rho\approx1$. We compare the advice-free search, \CC\ with two names and strong protection, and \CC\ with one name and demands proportional to $1/r$ at every lower rank ($m=1$, $b=\frac12$, $g_r=u/r$ and $u=0.3328$).

\begin{figure}[ht]\centering\includegraphics[width=.96\textwidth]{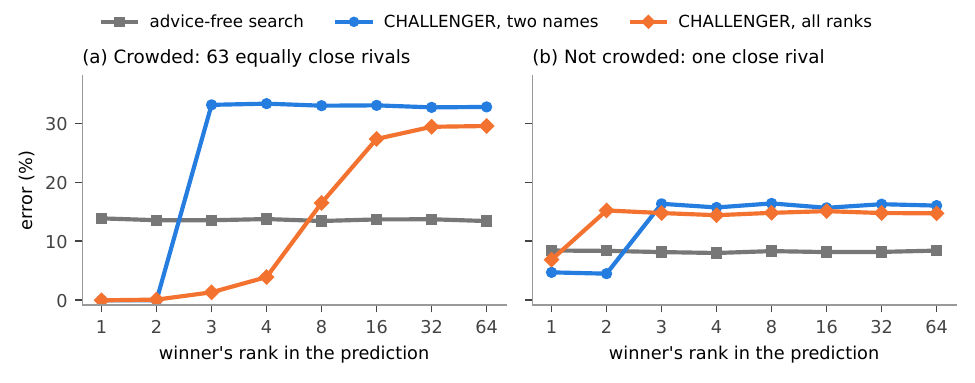}
\caption{Covering more ranks: 64 arms and a budget of 4{,}096. Compared with two names, covering all ranks saves a winner that is ranked just below them when the field is crowded, and gains little when there is one close rival. Other budgets are in \cref{tab:control}.}\label{fig:control}\end{figure}

\Cref{fig:control} shows the result. With the winner ranked third, extending protection to all ranks cuts the error from $33.1$ to $1.4\%$ when there are 63 equally close rivals, and from $16.4$ to $14.8\%$ when there is one. In the crowded field the extra cover costs almost nothing: if the winner is one of the two names, both rules almost never err, and the advice-free search errs in about $14\%$ of runs. With one close rival it has a price, because the second name loses its strong protection and the error at rank 2 rises from $4.5$ to $15.2\%$.

\Cref{prop:cut} settles the crowded field at large budgets: covering all ranks beats the advice-free search exactly when the winner has rank $1$ to $22$. The simulation shows the range growing towards this limit: full coverage is ahead up to rank 4 at a budget of 2{,}048 and up to rank 8 at 16{,}384. At rank 16, the advice-free search is still ahead at 16{,}384 ($0.2$ against $0.9\%$), but the exponent of full coverage is at least $1.4$ times as large, so the order must reverse at larger budgets.

\begin{table}[t]\centering\scriptsize\setlength{\tabcolsep}{4pt}
\caption{Covering more ranks: error (\%) by the winner's rank in the prediction, from 40{,}000 runs per cell over 20 random orders of the rivals.}\label{tab:control}
\begin{tabular}{@{}llcccccccc@{}}\toprule
Budget & Rule & 1 & 2 & 3 & 4 & 8 & 16 & 32 & 64\\\midrule
\multicolumn{10}{@{}l}{\emph{Crowded (63 rivals at gap 0.3)}}\\
2{,}048 & Advice-free search & 34.2 & 33.7 & 34.0 & 33.9 & 33.9 & 34.3 & 33.6 & 33.8 \\
 & Two names & 0.0 & 0.0 & 56.2 & 55.9 & 56.2 & 56.0 & 55.8 & 56.1 \\
 & All ranks & 0.1 & 4.1 & 12.4 & 20.7 & 41.0 & 51.6 & 53.7 & 53.4 \\
4{,}096 & Advice-free search & 13.9 & 13.6 & 13.6 & 13.8 & 13.4 & 13.7 & 13.7 & 13.4 \\
 & Two names & 0.0 & 0.0 & 33.1 & 33.3 & 33.0 & 33.1 & 32.7 & 32.8 \\
 & All ranks & 0.0 & 0.1 & 1.4 & 3.9 & 16.5 & 27.4 & 29.4 & 29.5 \\
8{,}192 & Advice-free search & 2.8 & 2.9 & 2.8 & 2.9 & 2.9 & 2.9 & 2.8 & 2.9 \\
 & Two names & 0.0 & 0.0 & 13.3 & 13.0 & 13.2 & 12.9 & 13.2 & 13.3 \\
 & All ranks & 0.0 & 0.0 & 0.0 & 0.2 & 2.8 & 8.5 & 9.7 & 9.6 \\
16{,}384 & Advice-free search & 0.2 & 0.2 & 0.1 & 0.2 & 0.2 & 0.2 & 0.2 & 0.2 \\
 & Two names & 0.0 & 0.0 & 2.6 & 2.7 & 2.6 & 2.7 & 2.7 & 2.6 \\
 & All ranks & 0.0 & 0.0 & 0.0 & 0.0 & 0.1 & 0.9 & 1.4 & 1.3 \\
\multicolumn{10}{@{}l}{\emph{Not crowded (nearest gap 0.08, others 1.5)}}\\
2{,}048 & Advice-free search & 16.1 & 16.2 & 16.2 & 16.6 & 16.4 & 16.2 & 16.3 & 16.6 \\
 & Two names & 11.6 & 11.7 & 24.3 & 24.6 & 23.6 & 24.2 & 23.9 & 23.9 \\
 & All ranks & 15.1 & 22.9 & 22.9 & 23.4 & 22.7 & 22.3 & 23.0 & 23.0 \\
4{,}096 & Advice-free search & 8.4 & 8.4 & 8.2 & 8.0 & 8.3 & 8.2 & 8.2 & 8.4 \\
 & Two names & 4.7 & 4.5 & 16.4 & 15.7 & 16.4 & 15.7 & 16.3 & 16.1 \\
 & All ranks & 6.9 & 15.2 & 14.8 & 14.4 & 14.8 & 15.1 & 14.8 & 14.7 \\
8{,}192 & Advice-free search & 2.5 & 2.5 & 2.3 & 2.4 & 2.4 & 2.3 & 2.5 & 2.5 \\
 & Two names & 0.9 & 0.8 & 7.6 & 8.2 & 7.9 & 8.1 & 8.2 & 7.5 \\
 & All ranks & 1.7 & 7.0 & 7.2 & 6.9 & 6.7 & 6.9 & 7.2 & 6.6 \\
16{,}384 & Advice-free search & 0.3 & 0.2 & 0.3 & 0.3 & 0.3 & 0.2 & 0.2 & 0.2 \\
 & Two names & 0.1 & 0.0 & 2.5 & 2.6 & 2.5 & 2.4 & 2.2 & 2.5 \\
 & All ranks & 0.1 & 1.9 & 1.9 & 1.8 & 1.8 & 1.8 & 1.7 & 1.8 \\\bottomrule
\end{tabular}\end{table}

\subsection{A shortlist can help even when it misses the winner}\label{sec:rival}
Take the field with one close rival, hold all 64 means fixed and keep the winner at rank 3, off the list. Moving its closest rival from rank 4 to rank 1 cuts the error of \CC\ with two names from $16.3$ to $4.6\%$ at a budget of 4{,}096. The list is wrong in both cases. The advice-free search stays at $8.3\%$.
Listing the rival moves the hardest comparison into the final contest, where samples are plentiful. The winner then only has to beat distant arms to become the challenger. When the rival is unlisted, the two must be separated in Stage 1 with far fewer samples. This is why strong wrong names cost less than weak ones, and why a likely runner-up can deserve a place on the list.

\end{document}